\pdfoutput=1
\documentclass[10pt,twocolumn,letterpaper]{article}

\usepackage[pagenumbers]{cvpr}

\usepackage{placeins}

\definecolor{cOurs}{HTML}{2A78D6}
\definecolor{cVOCA}{HTML}{EB6834}
\definecolor{cBasalt}{HTML}{1BAF7A}
\definecolor{cDIS}{HTML}{8E5BD0}
\definecolor{cTrack}{HTML}{0A7D4F}

\definecolor{cvprblue}{rgb}{0.21,0.49,0.74}
\usepackage[pagebackref,breaklinks,colorlinks,allcolors=cvprblue]{hyperref}

\def\confName{CVPR}
\def\confYear{2027}

\title{Tracking Between Frames: High-Rate On-Chip Motion Priors for Visual Odometry}

\author{
Bharghav Kota$^{1,2,3}$\quad Paul Fox$^{3}$\quad Mateo de Mayo$^{4,5}$\quad Nouri Alexander Hilscher$^{4}$\\[1pt]
Daniel Cremers$^{4,5}$\quad Yulia Sandamirskaya$^{3}$\\[2pt]
{\small $^{1}$ETH Z\"urich\quad $^{2}$University of Zurich\quad $^{3}$ZHAW Zurich University of Applied Sciences}\\
{\small $^{4}$Technical University of Munich\quad $^{5}$Munich Center for Machine Learning}\\[1pt]
{\tt\small \{kotv, foxp, sank\}@zhaw.ch\quad \{mateo.demayo, nouri.hilscher, cremers\}@tum.de}
}

\begin{document}
\twocolumn[{%
\renewcommand\twocolumn[1][]{#1}%
\maketitle
\vspace{-3em}
\begin{center}
  \centering
  \includegraphics[width=0.84\linewidth]{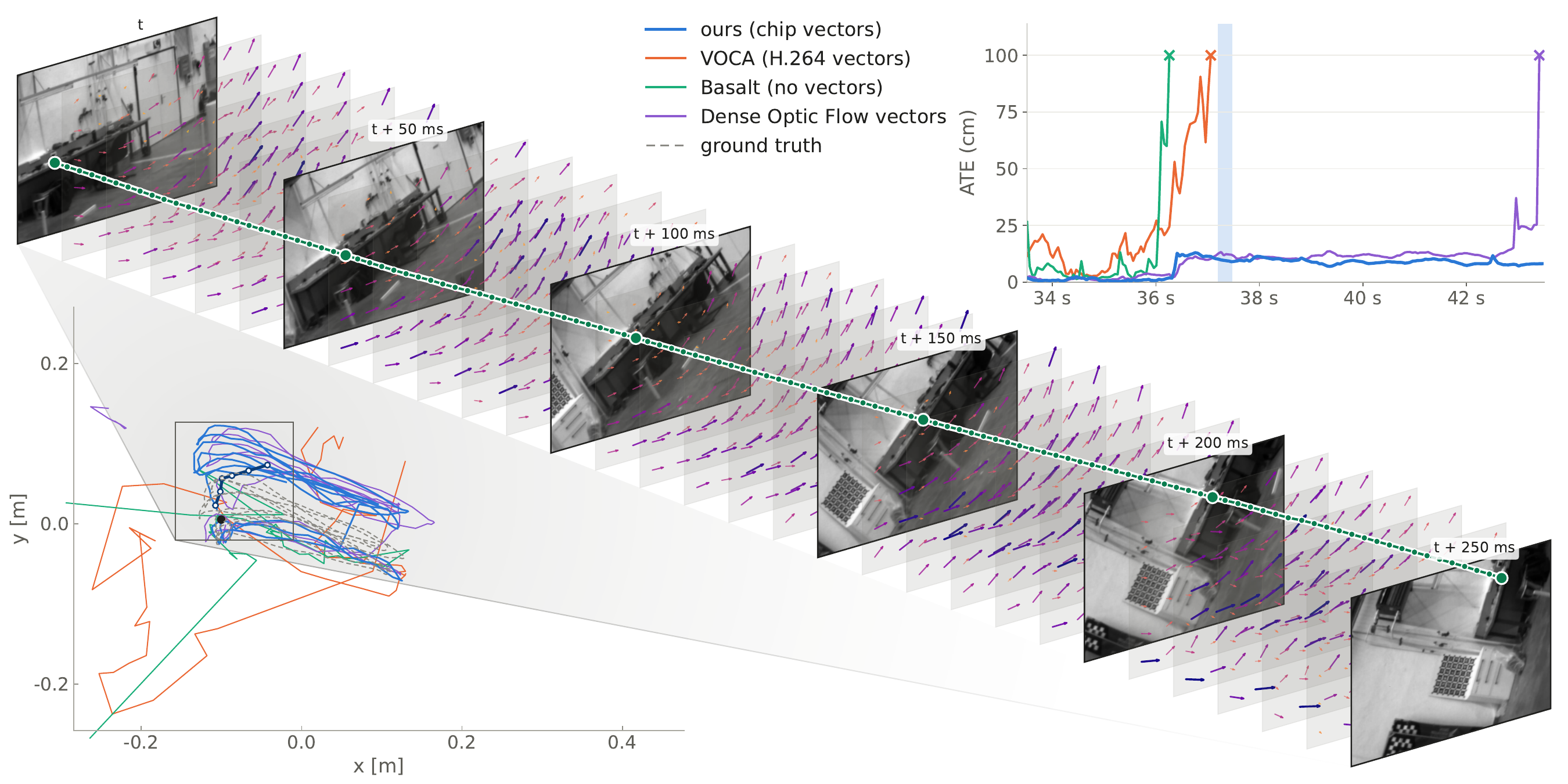}

\captionof{figure}{\textbf{Tracking between decoded frames.} Fast roll sequence (ROL-F) decoded at 20\,fps. Bottom left: estimated trajectories over the ground truth; top right: ATE over time. The frame stack zooms into the 250\,ms interval highlighted in the ATE plot. Although images are decoded only every 50\,ms, the sensor provides motion vectors for every 8$\times$8 block at 2\,ms intervals (only 5 out of 25 P-frames visualized). We fit a motion model at each step and chain the estimates between decoded frames (shown for \textcolor{cTrack}{one feature}). In this segment, \textcolor{cVOCA}{VOCA} loses track, \textcolor{cBasalt}{Basalt} has already failed, and \textcolor{cDIS}{DIS} drifts from the ground truth, while \textcolor{cOurs}{our method} maintains accurate tracking.}
  \label{fig:teaser}
\end{center}
\vspace{0em}
}]
\begin{abstract}

Robust camera tracking is a fundamental capability of any perception stack. KLT (Kanade-Lucas-Tomasi) feature tracking has become the standard in commercial computer vision systems due to its low computational overhead and ease of parallelization~\cite{bouguet2001}. However, it remains brittle to large inter-frame displacements since it requires good initialization. Increasing the frame rate can mitigate this issue but increases power consumption and bandwidth. The SynSense Aeveon is an image sensor that reduces the costs of high-frame-rate capture by compressing its VGA stream using on-chip wavelet encoding with configurable intra-frame period at up to 1000\,fps, and produces one motion vector per 8×8 block for every frame. We propose Aeveon-VOCA, a codec-aware visual odometry system that extends VOCA, originally designed for H.264 motion vectors, for high-speed tracking with these chip vectors. We show that these high-rate motion vectors let a KLT feature tracker follow motion at the sensor’s full frame rate while decoding 50× fewer frames. To evaluate the tracking performance of the system, we record the first handheld high-frame-rate stereo visual odometry dataset with Aeveon, with challenging fast motion and motion-capture ground truth. At 20\,fps, Aeveon-VOCA completes 76\,\% of the sequences, 1.6$\times$ more than the codec-aware VOCA and 2.7$\times$ more than KLT tracking without a prior, and it matches KLT tracking's performance at 100\,fps while decoding 5$\times$ fewer frames with 3.3$\times$ less compute in real time on a single laptop CPU core.

\end{abstract}
    
\section{Introduction}
\label{sec:intro}
Any mobile system that attempts to understand the world and navigate in it needs to have an estimate of its self-motion from its sensor observations. This task is known as Odometry. Practical systems often deploy cameras and perform Visual Odometry (VO) or Visual-Simultaneous Localization and Mapping (V-SLAM). Accurate VO is essential, since downstream components such as SLAM, spatial understanding, and navigation all depend on it.  Visual odometry is a mature field, with feature-based~\cite{usenko2020basalt,campos2021orbslam3,qin2018vins}, direct~\cite{engel2018dso,forster2017svo} and learning based~\cite{teed2021droid,teed2023dpvo} systems. These frame-based camera methods tend to fall short in high-speed scenarios, which induce motion blur and large optical flow between consecutive frames. ~\cite{gallego2022survey,delmerico2019uzhfpv}.

Naturally, a brute force approach in the frame domain is to use a high frame rate camera to decrease inter-frame motion, making it easier to establish correspondences in adjacent frames. However, every additional frame has to be read out, decoded and tracked. A stereo camera setup at 500\,fps and VGA resolution (640$\times$480 pixels) produces over 18 gigabytes of images per minute, all of which the VO needs to process~\cite{handa2012hfr}.  Event cameras attempt to eradicate this problem by transmitting sparse, high temporal resolution visual information, making them a strong fit for challenging settings with fast motion and high dynamic range~\cite{gallego2022survey,zhou2021esvo,klenk2024devo}. Events generated by these cameras introduce a different sampling of visual information: they are asynchronous and sparse, which makes them efficient, but incompatible with the mature frame-based methods. The frame-based methods have to be redesigned for event data~\cite{gallego2022survey,messikommer2020asynet}. Codec-aware VO takes a third route: VOCA~\cite{voca2026} reuses the motion vectors of a H.264 video encoder as priors for KLT tracking. These priors are computed by the encoder on the same low-rate frames that the odometry sees, and they fail when the motion between frames becomes large.

We address this problem in the frame domain while sidestepping these tradeoffs with the Aeveon, a new sensor that encodes intra-frames (I-frames) with a wavelet transform and inter-frames (P-frames) with motion vectors and wavelet-coded residuals. This enables the camera to stream up to a 1000\,fps with 4x less bandwidth than a conventional frame camera of the same resolution. In our work, we show that the sensor's high-rate motion vectors, available as a by-product of encoding, can serve as a robust prior for inter-frame KLT tracking, even when image frames are decoded sparsely (\cref{fig:teaser}). This gives us capabilities to use Aeveon as a 10\,fps camera while still observing the motion at the sensor's full rate of 500\,fps - thus sustaining tracking at lower frames rates without additional encoding-decoding compute overhead. 

To summarize, we make the following contributions: \textbf{(1)} Aeveon-VOCA: A causal Codec-aware stereo VO method for high speed optical flow scenarios with on-chip wavelet compression cameras.
\textbf{(2)}An extensive benchmark showing that Aeveon-VOCA achieves state-of-the-art robustness at low VO rates, even when decoding 50$\times$ fewer frames (10 of 500\,fps).
\textbf{(3)} A 25 sequence high-speed hand held Stereo-inertial dataset with Motion Capture ground truths to benchmark Visual Odometry algorithms with the new sensor.

\section{Related Work}
\label{sec:related_work}

\paragraph{Visual odometry.}
Visual odometry pipelines are broadly classified into feature-based, direct and learning based approaches. Feature-based systems split the problem into a frontend and a backend. The frontend detects sparse keypoints and associates them across frames, either by tracking them with KLT~\cite{lucas1981,tomasi1991,bouguet2001}, as in Basalt~\cite{usenko2020basalt}, VINS~\cite{qin2018vins} and OpenVINS~\cite{geneva2020openvins}, or by matching descriptors, as in ORB-SLAM3~\cite{campos2021orbslam3}. The backend then estimates poses and landmarks from these correspondences, with a filter~\cite{geneva2020openvins}, a sliding-window optimization~\cite{usenko2020basalt,qin2018vins}, or a keyframe map with bundle adjustment and loop closure~\cite{campos2021orbslam3}. Direct methods instead estimate motion by minimizing a photometric error over image intensities, densely~\cite{newcombe2011dtam}, semi-densely~\cite{engel2014lsdslam}, on a sparse set of high-gradient pixels~\cite{engel2018dso,wang2017stereodso}, or semi-directly, combining direct alignment with feature-based mapping~\cite{forster2017svo}; they use more of the image than keypoints, but are sensitive to illumination changes~\cite{park2017illumination}. Learning based systems~\cite{teed2021droid,teed2023dpvo} and matchers~\cite{detone2018superpoint,lindenberger2023lightglue} are more robust to large motion but require a high performance GPU, which limits their use on resource-constrained platforms. 

\paragraph{Codec-aware VO and SLAM.}
Video encoders estimate block motion to compress the stream, and two algorithms reuse it for localization: MoV-SLAM~\cite{movslam2023} builds a SLAM system on the motion vectors of a compressed video; VOCA~\cite{voca2026}, the work closest to ours, encodes the camera frames with H.264 and uses the encoder's motion vectors to initialize KLT in Basalt, which makes VO robust to compression artifacts. In both approaches, the vectors describe the motion between the same low-rate frames that the odometry tracks and are computed by an encoder on the host computer. Video encoders choose each motion vector to minimize the coding cost, not to recover the true motion ~\cite{voca2026}. Their vectors are therefore unreliable wherever a wrong match compresses better, and they fail entirely once the motion between frames exceeds the encoder's search range.

\paragraph{Compressed-domain vision.}
Beyond localization, low-rate motion vectors and other codec data have been used as a low-cost motion signal for action recognition~\cite{zhang2016mvcnn,wu2018coviar,shou2019dmcnet} and as a prior for optical flow~\cite{mvflow2023,zouein2025av1} At the other end of the spectrum, focal-plane vision sensors can perform processing directly on the sensor and output only needed visual information. SCAMP is a programmable vision chip that supports feature tracking and visual odometry within its SIMD pixel array~\cite{bose2017vo,murai2020bitvo,bose2025scamp}. Aeveon occupies an intermediate point: it combines on-chip wavelet encoding with inter-frame block matching and streams both its encoded frames and its high-rate motion vectors, from which a conventional VO decodes only as many frames as it needs.

\paragraph{Event cameras.}
Event cameras~\cite{gallego2022survey} report per-pixel brightness changes with microsecond latency, capturing fast motion without motion blur, and have enabled high-speed VO~\cite{mueggler2017event,zhou2021esvo,klenk2024devo} and feature tracking between frames~\cite{gehrig2020eklt}. These methods require an event sensor and algorithms designed for its asynchronous output. Our sensor instead provides the motion between frames as block vectors on the frame grid, which a standard KLT tracker can use to seed its initial guesses.

\paragraph{High-speed VO datasets.}
Frame-based VO datasets record at 10--60\,fps~\cite{burri2016euroc,schubert2018tumvi,geiger2012kitti,cortes2018advio,monado2025slam,delmerico2019uzhfpv}, and high-speed benchmarks rely on event cameras~\cite{zhu2018mvsec,gehrig2021dsec,evslam2026}. Our dataset provides stereo frames at 500\,fps with on-chip motion vectors and wavelet transformed intra-frames with motion-capture ground truth, so the same motion can be evaluated at any decoded frame rate.

\section{Method}
\label{sec:method}

\subsection{Sensor and output stream}
\label{sec:sensor}

The Aeveon is a monochrome VGA (640$\times$480) global-shutter image sensor providing an image stream at up to 1000\,fps. It encodes the stream on the chip, combining I-frame and P-frame coding at a configurable ratio.
In I-frames, each 8$\times$8 block is transformed using a three-level Haar wavelet transform, and coefficients below a configurable threshold are discarded. The remaining coefficients encode the block's intensity structure, and their distribution also measures the block's local texture and its dominant direction.
P-frames encode motion relative to the previous frame. For each of the 80$\times$60 blocks, Aeveon performs on-chip block matching and outputs an integer displacement vector within $\pm$7\,px, together with a wavelet-coded residual. Thus, the sensor provides a dense motion-vector field at its native frame rate as a by-product of encoding.
The sensor also supports a purely intra-frame mode, raw streaming and event-based output modes, which we do not use in this work.

\subsection{Overview}
The sensor outputs an encoded binary stream at 500\,fps, but we decode only a sparse subset of its I-frames for VO (Visual Odometry), \eg 10 per second. In fast motion, between two decoded frames the scene can move by more than a hundred pixels, too far for KLT to find a feature from its previous position alone. The motion vectors, which the sensor computes anyway as a by-product of its inter-frame block matching, observe this motion in small steps and produces one motion vector field every 2\,ms, in each of which the image moves by only a handful of pixels. Our idea is to turn these small, noisy steps into one prediction of where each feature has moved, and to start KLT there. Concretely, let $t_j$ and $t_{j+1}$ be two consecutive VO frames and $k = 1,\dots,K$ the sensor steps between them ($K = 50$ at 10\,fps). For each step we fit a simple global motion model $S_k$ to its block vectors (\cref{sec:model}), chain the $K$ models into the motion over the whole interval (\cref{sec:chain}), and use it as the initial guess for every tracked feature (\cref{sec:klt}). The prior uses only data that has arrived by $t_{j+1}$, so it is purely causal and can be adapted for real-time systems. In our recordings every fifth sensor frame is an I-frame, so I-frames arrive every 10\,ms and the four P-frames in between carry the motion vectors.

\subsection{A robust motion model per sensor step}
\label{sec:model}
Each step provides vectors $\mathbf{v}_i\in\mathbb{Z}^2$ at the block centres $\mathbf{x}_i$, with $\mathbf{p}_i=\mathbf{x}_i-\mathbf{v}_i$ the block's position in the previous sensor frame.
Everything we need besides the vectors is read from the wavelet coefficients of the latest I-frame, at most four steps (8\,ms) old, so the prior stays strictly causal and never needs a decoded image.

\paragraph{Textured blocks.}

In blocks with little texture, block matching returns arbitrary displacements that do not reflect the actual motion. We therefore use the wavelet coefficients to measure local texture. Specifically, the sum of the absolute detail coefficients,
$\tau_i=\alpha\sum_{(u,v)\neq(0,0)}|c_i(u,v)|$,
provides a measure of local intensity variation~\cite{mallat1989wavelet}. We retain blocks with $\tau_i\geq\tau_{\min}$, where $\alpha$ scales the measure to the mean image gradient and $\tau_{\min}=5$ grey levels per pixel. 

\paragraph{Edge blocks.}

Blocks containing predominantly one-dimensional texture, such as straight edges or stripes, suffer from the aperture problem: motion is observable across the edge but ambiguous along it. Block matching may therefore return an arbitrary displacement along the edge, and since many blocks along the same edge tend to return the same wrong displacement, they are not rejected as outliers and bias the global motion fit. We identify these blocks directly from the wavelet coefficients, without reconstructing the image. The horizontal and vertical detail coefficients of the first two wavelet levels provide local intensity differences $g_x$ and $g_y$, from which we construct a structure tensor over the co-located coefficients of the block,
\begin{equation}
  T_i=\sum
  \begin{bmatrix}
    g_x^2 & g_xg_y\\
    g_xg_y & g_y^2
  \end{bmatrix},
\end{equation}
with eigenvalues $\lambda_1\geq\lambda_2$. We classify a textured block as an edge block if its coherence $c_i=(\lambda_1-\lambda_2)/(\lambda_1+\lambda_2)$ is at least $0.9$; its unit edge normal $\mathbf{n}_i$ is the eigenvector of $\lambda_1$. Edge blocks contribute only the component of their residual across the edge, $\mathbf{n}_i^\top\mathbf{r}_i$, to the fit and are not used to generate hypotheses; all other textured blocks contribute both components.

\paragraph{Similarity model.}
Within one 2\,ms step the image motion is small, and we describe the motion of the whole image by a two-dimensional similarity that maps current-frame to previous-frame coordinates:
\begin{equation}
  S_k(\mathbf{x})=A_k\mathbf{x}+\mathbf{t}_k,
  \qquad
  A_k=
  \begin{bmatrix}
    a_k & -b_k\\
    b_k & a_k
  \end{bmatrix}.
  \label{eq:sim}
\end{equation}
$A_k$ combines an in-plane rotation $\theta_k$ and a scale $s_k$ ($a_k=s_k\cos\theta_k$, $b_k=s_k\sin\theta_k$), and $\mathbf{t}_k$ the remaining translation; the model is linear in its four unknowns $\boldsymbol{\theta}_k=(a_k,b_k,\mathbf{t}_k)$.

\paragraph{Least-squares estimation.}
With the residual $\mathbf{r}_i=S_k(\mathbf{x}_i)-\mathbf{p}_i$, a set of inliers $\mathcal{I}$ split into full blocks $\mathcal{F}$ and edge blocks $\mathcal{E}$ gives the linear least-squares problem
\begin{equation}
  \min_{\boldsymbol{\theta}_k}\;\sum_{i\in\mathcal{I}\cap\mathcal{F}}\|\mathbf{r}_i\|^2+\sum_{i\in\mathcal{I}\cap\mathcal{E}}\big(\mathbf{n}_i^\top\mathbf{r}_i\big)^2,
  \label{eq:ls}
\end{equation}
two equations per full block and one per edge block. We solve its $4\times4$ normal equations in closed form, in image-centred coordinates; without edge blocks this is the classical closed-form similarity fit~\cite{umeyama1991}. A model is rejected if the normal equations are ill-conditioned, \eg if all inliers are edges of one direction, which leave the motion along that direction unobserved.

\paragraph{Robust estimation.}

To handle false matches, we first test two deterministic hypotheses instead of immediately resorting to random sampling. The first reuses the model of the previous step within the same I-frame group, since the motion changes little within 2\,ms. The second assumes a pure translation given by the mode of the two-dimensional histogram of the integer vectors of full blocks.

A block is classified as an inlier if its residual is below 2\,px: $\|\mathbf{r}_i\|<2$\,px for a full block and $|\mathbf{n}_i^\top\mathbf{r}_i|<2$\,px for an edge block. The previous-step model is accepted if at least 30\,\% of the usable blocks are inliers; otherwise, the better of the two hypotheses is accepted if it reaches this share. If neither does, we fall back to RANSAC~\cite{fischler1981}, sampling pairs of full blocks to generate similarity hypotheses, evaluated on an evenly strided subset of about 300 blocks, with an adaptive number of samples for 99.9\,\% confidence capped at 30. Starting from the accepted hypothesis, we alternate twice between inlier classification and refitting with \cref{eq:ls}.

A model is accepted only if at least 50 vectors are usable and the final inlier set contains at least 20 blocks. In our recordings, the previous-step model is accepted in 73\,\% of the steps and the histogram hypothesis in 25\,\%; only 2\,\% require the RANSAC fallback. Fitting one global model to about a thousand block vectors also averages out their integer quantization and individual matching noise, allowing sub-pixel motion estimates from integer-valued vectors.

\subsection{Chaining between VO frames}
\label{sec:chain}

We obtain the motion between consecutive VO frames by composing the similarity transformations estimated over the intervening sensor steps. Since each transformation maps current-frame coordinates to the previous frame, the mapping from VO frame $j+1$ to frame $j$ over $K$ steps is
\begin{equation}
  M_j=S_1\circ S_2\circ\dots\circ S_K,
  \label{eq:chain}
\end{equation}
where $S_K$, the newest step, is applied first.

I-frame steps provide no block vectors, and some P-steps yield no valid model. In both cases, we reuse the most recent earlier valid transformation. The prior for frame $j+1$ therefore uses only data that has arrived by $t_{j+1}$, so it is causal.

For a point $\mathbf{x}$ in VO frame $j+1$, the resulting transformation predicts its position in frame $j$, which we express as the forward displacement
\begin{equation}
  \mathbf{d}_j(\mathbf{x})=\mathbf{x}-M_j(\mathbf{x}).
\end{equation}

\subsection{KLT initialization}
\label{sec:klt}

We use Basalt's stereo visual odometry pipeline~\cite{usenko2020basalt}
with the VOCA frontend~\cite{voca2026}, which we leave unchanged apart
from the blur described below. Each feature takes the prior of the 8$\times$8 block that contains it, \ie the displacement $\mathbf{d}$ of \cref{sec:chain} evaluated at the block centre. KLT is first initialized with this prior. If it fails, KLT is retried from the feature's previous position. If it succeeds, KLT is also run from the previous position as a check: a feature is discarded only if both runs converge but disagree by more than 0.05\,px, and kept if only the prior-initialized run converges. The prior thus recovers features that KLT alone loses under large motion. VOCA and the DIS prior use the same rule.

Before constructing the image pyramid, the decoded frames are smoothed
with a Gaussian filter of standard deviation $\sigma=1$\,px. This
reduces block artifacts introduced by the wavelet codec and improves
KLT tracking on the decoded images; all Basalt-based baselines use the same blur. All remaining components, including stereo
matching and the bundle-adjustment backend, are left unchanged from
Basalt.

\section{Dataset}
\label{sec:dataset}

\begin{figure*}[t]
  \centering
  \begin{minipage}[b]{0.32\linewidth}\centering
    \includegraphics[height=6.5cm]{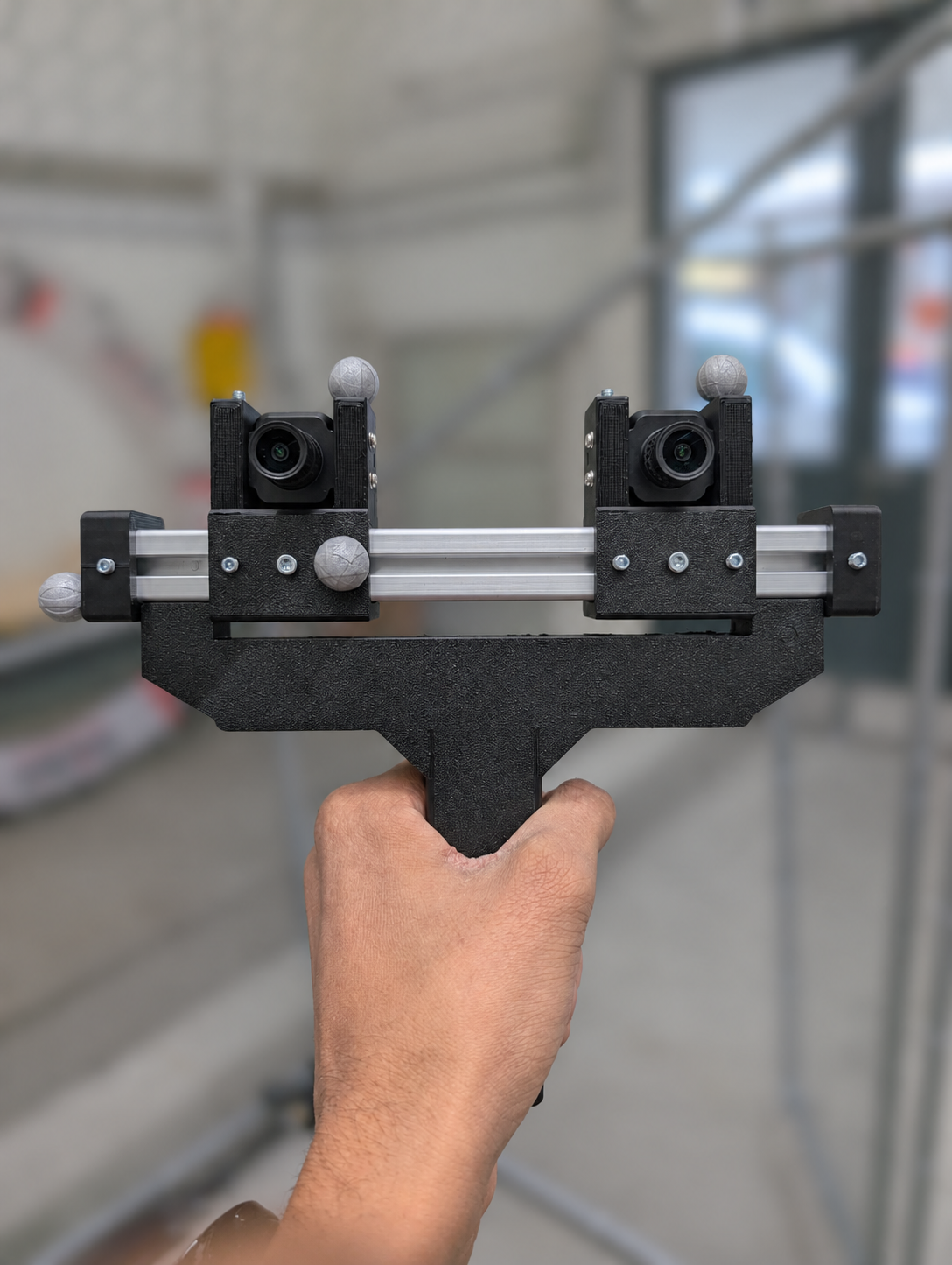}\\[1pt]
    {\small (a)}
  \end{minipage}\hfill
  \begin{minipage}[b]{0.66\linewidth}\centering
    \includegraphics[height=6.5cm]{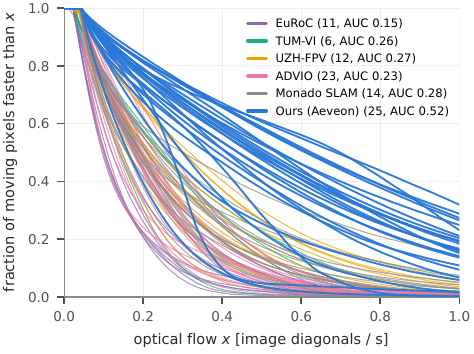}\\[1pt]
    {\small (b)}
  \end{minipage}
  \caption{\textbf{Dataset.} (a) The handheld stereo rig with two Aeveon sensors and motion-capture markers. (b) Image motion of our sequences and of public visual odometry datasets, in the style of~\cite{delmerico2019uzhfpv}: per sequence, the fraction of moving pixels whose optical flow is faster than $x$, in image diagonals per second, from dense Farneb\"ack flow between consecutive frames (ours: decoded frames 30\,ms apart; others: native frame rate, left camera), normalized by the image diagonal; pixels that move less than 1\,px are excluded. In brackets: number of sequences and median area under the curve.}
  \label{fig:dataset}
\end{figure*}

\paragraph{Setup.}
To record our sequences, we mount two Aeveon sensors as a stereo pair with a baseline of 102.3\,mm on a handheld rig with seven retro-reflective markers (\cref{fig:dataset}a). Both cameras stream at 500\,fps at VGA (640$\times$480) resolution, and we store the full encoded streams, from which every frame, every motion vector and every wavelet coefficient can be recovered. The lenses have a focal length of about 3.3\,mm, giving a field of view of 29.6$^\circ\times$22.4$^\circ$. Ground-truth poses are recorded at 120\,Hz by a motion-capture system with 42 Vicon cameras.

\paragraph{Calibration}
We provide calibration sequences for the camera intrinsics and the stereo extrinsics, the transformation between the motion-capture marker body and the camera, and a CAD model of the stereo rig including the marker positions. For the results in \cref{sec:experiments}, intrinsics and extrinsics are calibrated with Kalibr~\cite{furgale2013kalibr}.

\paragraph{Sequences.}
We record 25 sequences with a total duration of $\sim$36\,minutes (\cref{tab:sequences}), covering rotations about each axis, translations, walking, figure eights, egocentric motion and a dynamic scene, each at several speeds. The image motion ranges from near-static to over 25\,px per 10\,ms, \ie over 250\,px between frames at 10\,fps.

\begin{table}[t]
  \centering
  \caption{\textbf{Sequences}, all handheld, recorded in stereo at 500\,fps with motion-capture ground truth: 25 sequences, 35.7\,min. Dur.: evaluated duration in s. Image motion: median and 90th percentile of the dense optical flow between consecutive 100\,fps frames, in px per 10\,ms (as in \cref{fig:rank}). Codes: ROL / PAN / TLT: roll, pan, tilt; TS / TF: sideways, forward translation; RW: room walk, RWP: with panning, FT: fast with added texture; INF: figure eight; EGO: egocentric; DYN: person moving in the scene; S / M / F: slow, medium, fast.}
  \label{tab:sequences}
  \renewcommand{\arraystretch}{1.2}
  \footnotesize
  \begin{tabular*}{\columnwidth}{@{\extracolsep{\fill}}lrrrlrrr@{}}
    \toprule
    Seq. & Dur. & Med. & P90 & Seq. & Dur. & Med. & P90 \\
    \midrule
    ROL-S & 46 & 1.7 & 2.7   & RW-S  & 163 & 4.2 & 7.8 \\
    ROL-M & 48 & 3.9 & 6.8   & RW-M  & 163 & 10.2 & 17.0 \\
    ROL-F & 33 & 8.9 & 12.9  & RW-F  & 151 & 14.7 & 22.2 \\
    PAN-S & 35 & 2.4 & 3.3   & RW-FT & 156 & 15.8 & 23.9 \\
    PAN-M & 42 & 9.0 & 11.5  & RWP-S & 105 & 5.8 & 10.2 \\
    PAN-F & 48 & 17.8 & 25.5 & RWP-M & 104 & 12.1 & 17.3 \\
    TLT-S & 39 & 3.4 & 5.1   & RWP-F & 104 & 16.1 & 24.8 \\
    TLT-M & 45 & 7.0 & 9.8   & INF-S & 113 & 12.4 & 19.2 \\
    TLT-F & 44 & 15.2 & 23.1 & INF-F & 113 & 15.4 & 23.7 \\
    TS-S  & 82 & 2.7 & 5.2   & EGO-S & 111 & 5.7 & 11.3 \\
    TS-F  & 68 & 6.7 & 13.9  & EGO-F & 93 & 7.2 & 16.1 \\
    TF-S  & 83 & 2.6 & 7.7   & DYN   & 102 & 4.0 & 10.9 \\
    TF-F  & 52 & 6.3 & 17.9  &       &     &     &      \\
    \bottomrule
  \end{tabular*}
\end{table}

\section{Experiments}
\label{sec:experiments}
In this section, we describe our evaluation metrics, choice of baselines to evaluate against and discuss our key findings.
\subsection{Setup}
\label{sec:setup}
\paragraph{Metrics.}
We evaluate our method in a purely stereo VO setting and report the two common trajectory metrics: the absolute trajectory error (ATE, in m) after SE(3) alignment of the whole trajectory, and the relative trajectory error (RTE, in cm)~\cite{zhang2018trajevo} over windows of 0.3\,s. Since we compare VO rates from 10 to 100\,fps, we define the RTE window in time rather than in frames, so that it is the same at every rate.
A run fails if it diverges (ATE $\geq$ 10\,m or RTE $\geq$ 10\,cm) or aborts. A SLAM system that starts a new map after losing track also fails (a reset) if its largest map covers at most half of the frames; otherwise, we evaluate its largest map.
The success rate (SR) is the share of the 25 sequences a method completes, \ie with both ATE and RTE below divergence thresholds, and ATE and RTE are medians over those sequences. The per-sequence grids of \cref{fig:rank} mark divergence per metric and therefore rank slightly more sequences than \cref{tab:main} counts.
Since the results of our method and of the two SLAM systems are stochastic, we report the median over three runs. 

\paragraph{Baselines.}
Our method is a prior that seeds KLT tracking in the Basalt VO system. The first baseline is therefore Basalt without a prior (\emph{Basalt}). Secondly, we compare with VOCA~\cite{voca2026}, the work closest to ours, which seeds KLT with the motion vectors of an H.264 encoder, here applied to the same frames encoded on the host. Thirdly, we use (\emph{DIS}~\cite{kroeger2016dis}) that computes dense optical flow between two VO frames that is then used as a prior. All three methods run in the same Basalt VO with the same frontend, so that only the prior differs.
Finally, we compare with two SLAM systems: MoV-SLAM~\cite{movslam2023}, which builds on codec motion vectors and runs on the H.264 encoding, and ORB-SLAM3~\cite{campos2021orbslam3}, a widely used feature-based system (stereo, loop closing off), on the Aeveon frames.

\begin{table}[t]
  \centering
  \caption{\textbf{Main results.} We report the performance of Aeveon-VOCA on our 25 recorded sequences at VO rates of 20 and 10\,fps (higher VO rates are discussed in the supplementary material). A run fails if it diverges (ATE $\geq$ 10\,m or RTE $\geq$ 10\,cm), aborts, or, for SLAM systems that start a new map, if its largest map covers at most half of the frames. RTE and ATE are medians over the sequences a method completes (--: fewer than five); SR (success rate) is the share of the 25 sequences it completes.}
  \label{tab:main}
  \renewcommand{\arraystretch}{1.2}
  \footnotesize
  \setlength{\tabcolsep}{3pt}
  \resizebox{\columnwidth}{!}{%
  \begin{tabular}{@{}l|ccc|ccc@{}}
    \toprule
    & \multicolumn{3}{c|}{20\,fps} & \multicolumn{3}{c}{10\,fps} \\
    Method & RTE [cm] & ATE [m] & SR [\%] & RTE [cm] & ATE [m] & SR [\%] \\
    \midrule
    Basalt~\cite{usenko2020basalt} & 1.21 & 0.72 & 28 & -- & -- & 4 \\
    VOCA~\cite{voca2026} & 1.35 & 0.52 & 48 & 1.68 & 0.60 & 40 \\
    DIS prior~\cite{kroeger2016dis} & \textbf{1.09} & \textbf{0.29} & 52 & 1.12 & 0.54 & 36 \\
    \midrule
    ORB-SLAM3~\cite{campos2021orbslam3} & -- & -- & 16 & -- & -- & 12 \\
    MoV-SLAM~\cite{movslam2023} & -- & -- & 12 & -- & -- & 4 \\
    \midrule
    Aeveon-VOCA (ours) & 1.46 & 0.34 & \textbf{76} & \textbf{1.10} & \textbf{0.34} & \textbf{48} \\
    \bottomrule
  \end{tabular}}
\end{table}

\begin{table}[t]
  \centering
  \caption{\textbf{Ablations}, each changing one component: sequences completed (of 25, protocol of \cref{tab:main}, three runs) and the median over the sequences that both complete of the per-sequence RTE ratio to the full method. Earlier version: RANSAC, no edge model and saturated vectors dropped together. All variants use the same VO and blur.}
  \label{tab:ablation}
  \renewcommand{\arraystretch}{1.2}
  \footnotesize
  \setlength{\tabcolsep}{4pt}
  \resizebox{\columnwidth}{!}{%
  \begin{tabular}{@{}lcccc@{}}
    \toprule
    & \multicolumn{2}{c}{sequences completed} & \multicolumn{2}{c}{RTE vs.\ full} \\
    Variant & 20\,fps & 10\,fps & 20\,fps & 10\,fps \\
    \midrule
    \textbf{Aeveon-VOCA (ours)} & \textbf{19} & \textbf{12} & 1.00 & 1.00 \\
    \midrule
    no edge model & 14 & 10 & 1.00 & 1.00 \\
    no texture filter & 17 & 11 & 1.00 & 1.04 \\
    saturated vectors dropped & 17 & 12 & 0.99 & 1.00 \\
    RANSAC instead of fast fit & 18 & 11 & 1.00 & 1.00 \\
    raw vectors chained, no model & 13 & 9 & 1.28 & 1.60 \\
    \bottomrule
  \end{tabular}}
\end{table}

\begin{table}[t]
  \centering
  \caption{\textbf{Single-core compute} in seconds per second of stereo video (one thread on one performance core; VO: median over three sequences). Below 1\,s is real time on one laptop CPU core.}
  \label{tab:cost}
  \renewcommand{\arraystretch}{1.2}
  \footnotesize
  \setlength{\tabcolsep}{3.5pt}
  \begin{tabular}{@{}llrrrr@{}}
    \toprule
    Method & Part & 100\,fps & 50\,fps & 20\,fps & 10\,fps \\
    \midrule
    Aeveon-VOCA (ours) & prior & 0.11 & 0.11 & 0.11 & 0.11 \\
     & decoding & 0.14 & 0.07 & 0.03 & 0.01 \\
     & VO & 2.92 & 1.33 & 0.47 & 0.22 \\
     & \textbf{total} & 3.17 & 1.51 & 0.61 & 0.34 \\
    \midrule
    DIS prior & flow & 6.89 & 3.50 & 1.18 & 0.75 \\
     & decoding & 0.14 & 0.07 & 0.03 & 0.01 \\
     & VO & 2.82 & 1.33 & 0.44 & 0.19 \\
     & \textbf{total} & 9.85 & 4.90 & 1.65 & 0.96 \\
    \midrule
    VOCA & encoding + dec. & 3.24 & 1.62 & 0.65 & 0.32 \\
     & VO & 2.46 & 1.12 & 0.35 & 0.14 \\
     & \textbf{total} & 5.71 & 2.74 & 1.00 & 0.47 \\
    \midrule
    Basalt & decoding & 0.14 & 0.07 & 0.03 & 0.01 \\
     & VO & 1.85 & 0.92 & 0.31 & 0.13 \\
     & \textbf{total} & 1.99 & 0.98 & 0.34 & 0.15 \\
    \bottomrule
  \end{tabular}
\end{table}

\subsection{Main results}
\label{sec:main}
\begin{figure*}[t]
  \centering
  \includegraphics[width=\linewidth]{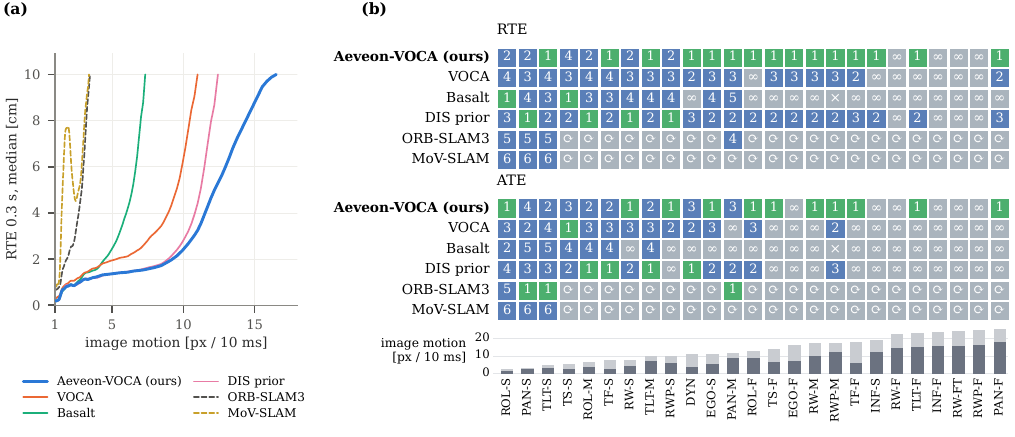}
  \caption{\textbf{Tracking under increasing image motion}, VO at 20\,fps (10\,fps in the supplement). Image motion: optical flow between consecutive 100\,fps frames~\cite{delmerico2019uzhfpv}. \textbf{(a)}~Median RTE of all 0.3\,s windows against their image motion; a curve ends at the dashed 10\,cm line where most windows fail. \textbf{(b)}~Rank per sequence by RTE (top) and ATE (bottom), sequences sorted by image motion (bars). Green: best; $\infty$: diverged in that metric; $\circlearrowright$: reset; $\times$: abort.}
  \label{fig:rank}
    \vspace{10pt}
\end{figure*}

\Cref{tab:main} summarizes the results on the 25 sequences at VO rates of 20 and 10\,fps, where the median motion between frames reaches about 35 and 70\,px, and \cref{fig:rank} compares all methods on every sequence at 20\,fps. At 100 and 50\,fps the motion between frames is small, and all Basalt-based methods reach a similar accuracy (median RTE of 1.5--1.6\,cm at 100\,fps, VOCA 1.9\,cm; full results in the supplement).

\paragraph{Robustness to fast motion.}
At low VO rates, our prior sustains tracking where the others fail. Aeveon-VOCA has the highest success rate, completing 76\,\% and 48\,\% of the sequences at 20 and 10\,fps, against at most 52\,\% and 40\,\% for the other priors, while Basalt without a prior and the two SLAM systems fail on most of them. As seen in \cref{fig:rank}, our method sustains tracking on the fastest sequences, long after the other prior-based methods have failed. This robustness does not come at the cost of accuracy. Since the medians in \cref{tab:main} cover only the sequences each method completes, ours includes the hard sequences the baselines fail on. On the sequences both complete, our method has an equal or lower RTE than every baseline at both rates, \eg 1.08 against 1.09\,cm for DIS (13 sequences) and 1.08 against 1.35\,cm for VOCA (12 sequences) at 20\,fps.

One could argue that a larger search range with a deeper image pyramid could bridge the large inter-frame motion. This helps only up to a point: extending Basalt's pyramid so that its coarsest image shrinks from 80$\times$60 to 40$\times$30\,px lets it complete 12 and 5 of the 25 sequences at 20 and 10\,fps (from 7 and 1), but shrinking it further to 20$\times$15\,px completes no additional sequence and roughly triples the RTE on the sequences that both complete. This matches the known limit of pyramidal KLT, which at our resolution is useful down to about 40$\times$30\,px~\cite{bouguet2001}: coarser levels smooth away the structure to be matched~\cite{lucas1981,sevillalara2014channel}, and errors made there propagate to the finer levels~\cite{revaud2015epicflow}. Our prior, with the default pyramid, completes 19 and 12 (details in the supplement).

\begin{figure}[t]
  \centering
  \includegraphics[width=\linewidth]{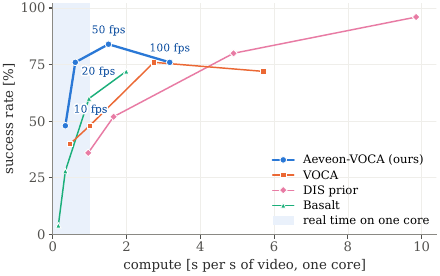}
  \caption{\textbf{Robustness against compute.} Success rate over the 25 sequences against single-core compute per second of stereo video, including decoding, for VO at 10, 20, 50 and 100\,fps (left to right along each line). The shaded region runs in real time on one core. }
  \label{fig:rate}
\end{figure}

\paragraph{Fewer decoded frames.}
The motion vectors replace most of the decoded frames: at 20\,fps, ours completes more sequences than Basalt at 100\,fps (76 against 72\,\%), with a lower median RTE on the 17 sequences both complete (1.46 against 1.51\,cm), while decoding and tracking a fifth of the frames at 3.3$\times$ less compute (\cref{fig:rate}).

\subsection{Ablation Study}
\label{sec:ablations}
We evaluate the contribution of each component of our motion prior, focusing on the benefits of per-step global motion estimation and reliability-based vector selection. \Cref{tab:ablation} reports the number of completed sequences at 20 and 10\,fps for each variant.

The ablations primarily affect robustness rather than tracking accuracy: no ablated variant completes a sequence that the full method fails on, and, apart from raw chaining, the RTE differs by at most 4\,\% on sequences completed by both methods. However, removing individual components substantially reduces the number of successfully completed sequences.

Directly chaining raw block motion vectors, without fitting a global motion model at each step, is particularly detrimental. This variant completes only 13 and 9 sequences at 20\,fps and 10\,fps, respectively, and exhibits 28\,\% and 60\,\% higher RTE on the sequences it completes. This demonstrates the importance of estimating a global motion model at every step rather than accumulating individual block displacements.

The edge-aware reliability model is particularly important for robust motion estimation. Without it, blocks along image edges contribute unreliable motion components parallel to the edge, which can introduce a spurious dominant motion direction and bias the robust fit. Consequently, five sequences fail at 20\,fps: two walking sequences, EGO-S, TF-F and PAN-F.

The remaining components provide complementary benefits. Retaining saturated vectors improves robustness to fast rotations, recovering PAN-F and TLT-F at 20\,fps. The texture filter suppresses unreliable estimates in poorly textured regions, recovering two additional sequences at 20\,fps and one at 10\,fps. Finally, deterministic hypothesis selection is both more efficient than RANSAC with 100 samples per step (\cref{sec:cost}) and more robust, recovering TLT-F at 20\,fps and one additional sequence at 10\,fps.

Together, these improvements increase the number of completed sequences compared with our earlier motion prior, which used RANSAC without edge-aware reliability estimation and discarded saturated vectors: from 16 to 19 at 20\,fps and from 11 to 12 at 10\,fps.

\subsection{Compute Cost}
\label{sec:cost}

We measure all components single-threaded on one performance core of an Intel i7-1365U laptop, including the full VO (\cref{tab:cost}). Per-step motion model fitting takes 0.032\,ms per sensor step and camera, making it 3.9$\times$ faster than RANSAC with 100 hypotheses (0.124\,ms). Computing texture and edge information from the I-frame coefficients adds 0.09 and 0.30\,ms per I-frame and camera, respectively. Overall, prior generation requires only 0.11\,s per second of stereo video, independent of the VO rate. Decoding the wavelet I-frames adds 0.69\,ms per frame and camera.

In comparison, DIS requires 29--38\,ms per frame pair and camera to compute dense optical flow between decoded frames. Its cost therefore scales with the VO rate, reaching 0.75\,s per second of video at 10\,fps and 6.9\,s at 100\,fps. VOCA additionally requires host-side H.264 encoding, taking 15\,ms per frame and camera.

Including decoding and VO, our complete pipeline takes 0.34 and 0.61\,s per second of video at 10 and 20\,fps, respectively, running in real time on a single core. DIS requires 0.96 and 1.65\,s, respectively, and therefore cannot run in real time at 20\,fps. The VO runs with Basalt's default settings on a single thread for all Basalt-based methods. With a prior, it costs more than plain Basalt, because the frontend also runs KLT from the previous feature positions (\cref{sec:klt}); this cost applies to every prior-based method and is included in all totals.

\subsection{Limitations and Future Work}
\label{sec:limitations}

The prior cannot help where the image moves faster than the sensor's search range of $\pm$7\,px per 2\,ms step allows. On the fastest sequences, tracking also breaks earlier: the three fast walking sequences and the fast figure eight fail for every method at 20\,fps, likely because motion blur, parallax and the narrow field of view leave too few trackable features between decoded frames. A larger search range per block would extend the range of the prior.
Secondly, a single similarity per step cannot represent strong parallax close to the camera; in EGO-F, near objects also defeat the stereo matching of every method.

\section{Conclusion}
\label{sec:conclusion}
We presented Aeveon-VOCA, a stereo visual odometry system that tracks fast camera motion while decoding and tracking only a few frames per second. It exploits a property of the Aeveon sensor: between full images, the chip measures the motion of every 8$\times$8 block every 2\,ms. Our method turns these noisy, integer block vectors into a prior for KLT tracking by fitting one robust motion model per step, using only the blocks whose motion is reliable, read directly from the wavelet coefficients, and chaining the models between two decoded frames.
On 25 handheld sequences with motion-capture ground truth, which we release as the first visual odometry dataset recorded with on-chip motion estimation, Aeveon-VOCA completes the most sequences at VO rates of 20 and 10\,fps (76 and 48\,\%, against at most 52 and 40\,\% for the baselines) and is as accurate as the best image-based prior where both succeed. It runs in real time on a single CPU core, and at 20\,fps it completes more sequences than KLT tracking on five times as many frames.

\section*{LLM Usage Statement}
We used Claude (Anthropic), an LLM-based coding and writing assistant, in this work. It assisted with grammar checks, rephrasing select sections, and writing plotting scripts to compute reported metrics and generate figures. All LLM-assisted text and code were manually verified for accuracy and correctness by the authors. All methods, experiments, results, and claims were designed by, and remain the sole responsibility of, the authors.

\pagebreak
{
    \small
    \bibliographystyle{ieeenat_fullname}
    \bibliography{main}
}

\clearpage
\setlength{\textwidth}{6in}
\setlength{\oddsidemargin}{0.25in}
\setlength{\evensidemargin}{0.25in}
\onecolumn
\begin{center}
  \Large\textbf{\thetitle}\\[0.5em]
  Supplementary Material
\end{center}
\vspace{0.5em}
\appendix
 
This supplement extends the evaluation of the main paper and describes the sensor, the method, the dataset and the evaluation protocol in more detail. \Cref{sec:supp_results} reports the results at all four VO rates and \cref{sec:supp_perseq} the results and trajectories per sequence. \Cref{sec:supp_pyramid} gives the details of the wider KLT search and \Cref{sec:supp_sensor,sec:supp_method,sec:supp_dataset,sec:supp_protocol,sec:supp_baselines} describe the sensor, the method, the dataset, the metrics and the baselines, including how we measure compute. Sequence codes are those of \cref{tab:sequences}.
 
\section{Results at all VO rates}
\label{sec:supp_results}
\begin{figure*}[htbp]
  \centering
  \includegraphics[width=\linewidth]{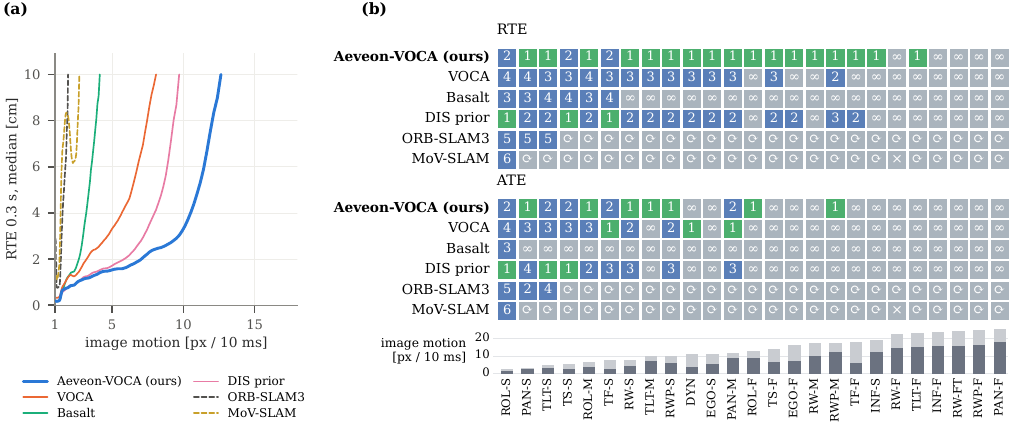}
  \caption{\textbf{Tracking under increasing image motion at 10\,fps} (\cref{fig:rank}: 20\,fps). (a)~Median RTE of all 0.3\,s windows against their image motion. (b)~Rank per sequence by RTE (top) and ATE (bottom), sequences sorted by image motion. Green: best; $\infty$: diverged in that metric; $\circlearrowright$: reset; $\times$: abort.}
  \label{fig:supp_rank10}
\end{figure*}

\Cref{fig:supp_rank10} repeats \cref{fig:rank} at 10\,fps, where the image moves about twice as far between decoded frames as at 20\,fps. Our method keeps the lowest RTE as the image motion grows and tracks up to the highest motion of all methods (a), and it ranks first on most sequences (b).

\paragraph{High VO rates.}
\Cref{tab:supp_main} extends \cref{tab:main} to VO rates of 100 and 50\,fps. At these rates the image moves only a few pixels between frames, so KLT tracking works without a prior, and our method's advantage shrinks. ORB-SLAM3 has the lowest ATE at these rates, as expected for a system that maintains a map of the room, but a higher RTE than ours. For applications such as VR, a low RTE matters more, since it is the local accuracy that users experience~\cite{voca2026}. MoV-SLAM runs through every sequence at 100 and 50\,fps without a map covering more than half of the frames, so it counts as a reset everywhere and completes no sequence at these rates (\cref{sec:supp_protocol}).

\begin{table*}[htbp]
  \centering
  \caption{\textbf{Results at all four VO rates} (\cref{tab:main}: 20 and 10\,fps). RTE [cm] and ATE [m]: medians over the sequences a method completes (--: fewer than five); SR [\%]: share of the 25 sequences it completes. Bold: best per column.}
  \label{tab:supp_main}
  \footnotesize
  \setlength{\tabcolsep}{4pt}
  \begin{tabular}{@{}l|ccc|ccc|ccc|ccc@{}}
    \toprule
    & \multicolumn{3}{c|}{100\,fps} & \multicolumn{3}{c|}{50\,fps} & \multicolumn{3}{c|}{20\,fps} & \multicolumn{3}{c}{10\,fps} \\
    Method & RTE & ATE & SR & RTE & ATE & SR & RTE & ATE & SR & RTE & ATE & SR \\
    \midrule
    Basalt~\cite{usenko2020basalt} & 1.57 & 0.50 & 72 & \textbf{1.28} & 0.33 & 60 & 1.21 & 0.72 & 28 & -- & -- & 4 \\
    VOCA~\cite{voca2026} & 1.94 & 0.63 & 72 & 1.91 & 0.55 & 76 & 1.35 & 0.52 & 48 & 1.68 & 0.60 & 40 \\
    DIS prior~\cite{kroeger2016dis} & 1.60 & 0.49 & \textbf{96} & 1.39 & 0.45 & 80 & \textbf{1.09} & \textbf{0.29} & 52 & 1.12 & 0.54 & 36 \\
    \midrule
    ORB-SLAM3~\cite{campos2021orbslam3} & 2.07 & \textbf{0.09} & 80 & 1.89 & \textbf{0.05} & 68 & -- & -- & 16 & -- & -- & 12 \\
    MoV-SLAM~\cite{movslam2023} & -- & -- & 0 & -- & -- & 0 & -- & -- & 12 & -- & -- & 4 \\
    \midrule
    Aeveon-VOCA (ours) & \textbf{1.52} & 0.42 & 76 & 1.41 & 0.44 & \textbf{84} & 1.46 & 0.34 & \textbf{76} & \textbf{1.10} & \textbf{0.34} & \textbf{48} \\
    \bottomrule
  \end{tabular}
\end{table*}
 
\paragraph{Accuracy on common sequences.}
In \cref{tab:main} the results for our method includes fast sequences that most baselines fail on, which raises its median. \Cref{tab:supp_paired} therefore compares the methods on the sequences both complete. Our RTE is equal to or lower than that of every Basalt-based baseline at every rate, \eg at 20\,fps 1.08 against 1.09\,cm for the DIS prior (13 sequences) and 1.08 against 1.35\,cm for VOCA (12 sequences).

\begin{table*}[htbp]
  \centering
  \caption{\textbf{Accuracy on the sequences both methods complete}: for each baseline, the number of sequences that it and our method both complete ($n$) and, on those, the median RTE [cm] and ATE [m] of ours / the baseline. Bold: the lower value of each pair (both if equal). (1): a single common sequence.}
  \label{tab:supp_paired}
  \footnotesize
  \setlength{\tabcolsep}{3pt}
  \resizebox{\textwidth}{!}{%
  \begin{tabular}{@{}l|ccc|ccc|ccc|ccc@{}}
    \toprule
    & \multicolumn{3}{c|}{100\,fps} & \multicolumn{3}{c|}{50\,fps} & \multicolumn{3}{c|}{20\,fps} & \multicolumn{3}{c}{10\,fps} \\
    Ours vs. & $n$ & RTE & ATE & $n$ & RTE & ATE & $n$ & RTE & ATE & $n$ & RTE & ATE \\
    \midrule
    Basalt~\cite{usenko2020basalt} & 17 & \textbf{1.52} / 1.63 & 0.54 / \textbf{0.51} & 15 & \textbf{1.21} / 1.28 & \textbf{0.32} / 0.33 & 7 & \textbf{0.80} / 1.21 & \textbf{0.07} / 0.72 & \multicolumn{3}{c}{(1)} \\
    VOCA~\cite{voca2026} & 16 & \textbf{1.54} / 1.94 & \textbf{0.56} / 0.63 & 19 & \textbf{1.41} / 1.91 & \textbf{0.44} / 0.55 & 12 & \textbf{1.08} / 1.35 & \textbf{0.29} / 0.52 & 9 & \textbf{0.98} / 1.52 & \textbf{0.31} / \textbf{0.31} \\
    DIS prior~\cite{kroeger2016dis} & 19 & \textbf{1.52} / 1.55 & \textbf{0.42} / 0.44 & 20 & \textbf{1.39} / \textbf{1.39} & \textbf{0.43} / 0.45 & 13 & \textbf{1.08} / 1.09 & \textbf{0.12} / 0.29 & 9 & \textbf{0.98} / 1.12 & \textbf{0.31} / 0.54 \\
    ORB-SLAM3~\cite{campos2021orbslam3} & 17 & \textbf{1.42} / 1.90 & 0.41 / \textbf{0.05} & 17 & \textbf{1.34} / 1.89 & 0.36 / \textbf{0.05} & 4 & \textbf{0.53} / 0.95 & \textbf{0.03} / \textbf{0.03} & 3 & \textbf{0.41} / 1.80 & \textbf{0.02} / 0.21 \\
    MoV-SLAM~\cite{movslam2023} & \multicolumn{3}{c|}{--} & \multicolumn{3}{c|}{--} & 3 & \textbf{0.53} / 1.37 & \textbf{0.03} / 0.14 & \multicolumn{3}{c}{(1)} \\
    \bottomrule
  \end{tabular}}
\end{table*}
\FloatBarrier
\section{Per-sequence results}
\label{sec:supp_perseq}
\Cref{tab:supp_seq100,tab:supp_seq50,tab:supp_seq20,tab:supp_seq10} list the ATE and RTE of every method on every sequence at each VO rate. Sequences are sorted by image motion, as in \cref{fig:rank}b. A value is given for each metric unless the run diverged in that metric ($\infty$); $\circlearrowright$ marks a reset and $\times$ an abort. The MED and SR rows repeat \cref{tab:supp_main}.

\paragraph{Sequences that every method fails.}
At 20\,fps, six sequences fail for every method: RW-F, RW-FT, RWP-F, INF-F, EGO-F and INF-S. On the first four, the three fast walking sequences and the fast figure eight, tracking likely breaks because motion blur, parallax and the narrow field of view leave too few trackable features between decoded frames (\cref{sec:limitations}). In EGO-F, objects close to the camera defeat the stereo matching of every method (\cref{sec:limitations}), and in INF-S our trajectory jumps, which shifts all later poses and puts its ATE above the 10\,m threshold even though its RTE stays at 3.11\,cm.

\begin{figure*}[htbp]
  \centering
  \setlength{\tabcolsep}{2pt}
  \begin{tabular}{@{}cc@{}}
    \includegraphics[width=0.42\linewidth]{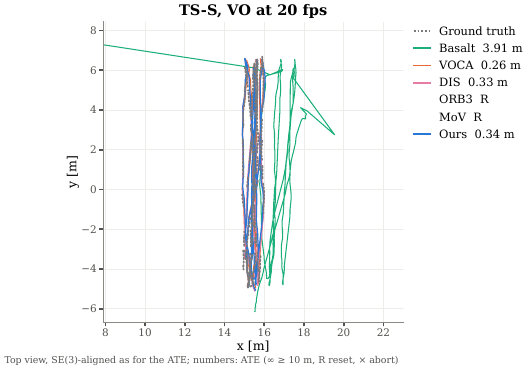} &
    \includegraphics[width=0.42\linewidth]{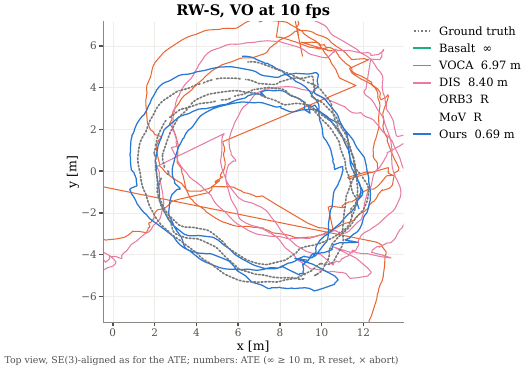} \\
    \includegraphics[width=0.42\linewidth]{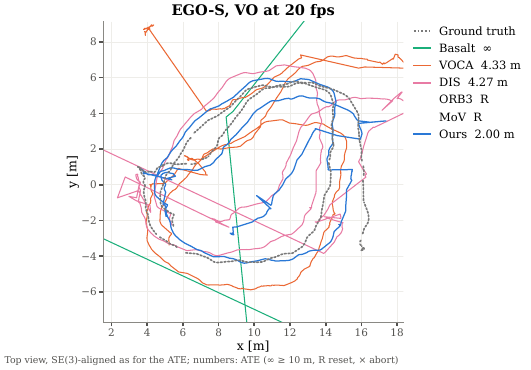} &
    \includegraphics[width=0.42\linewidth]{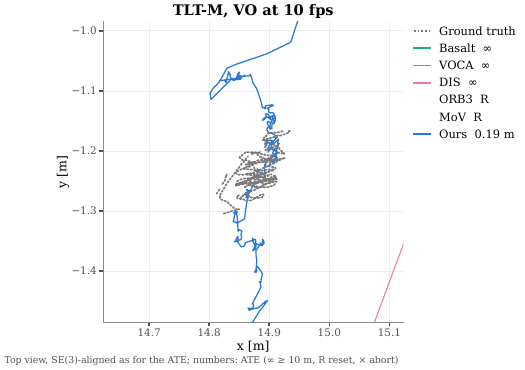} \\
    \includegraphics[width=0.42\linewidth]{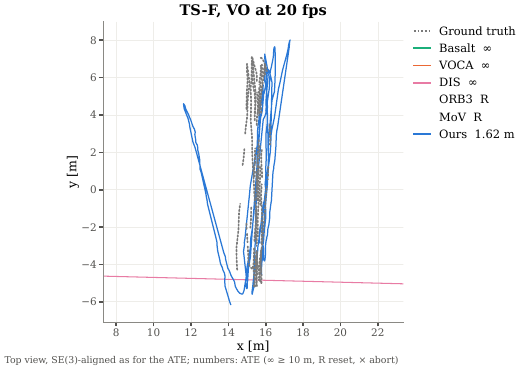} &
    \includegraphics[width=0.42\linewidth]{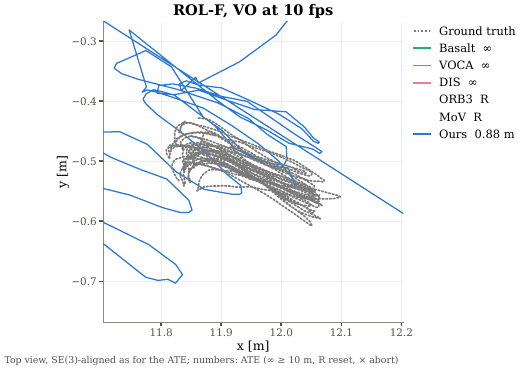} \\
    \includegraphics[width=0.42\linewidth]{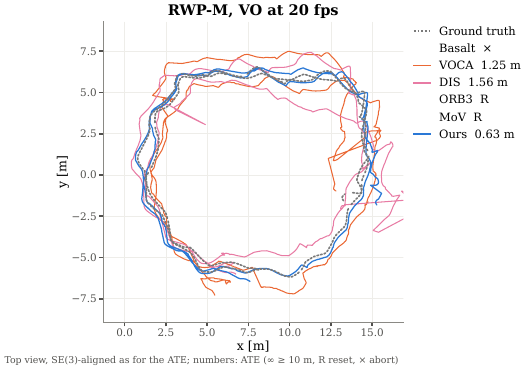} &
    \includegraphics[width=0.42\linewidth]{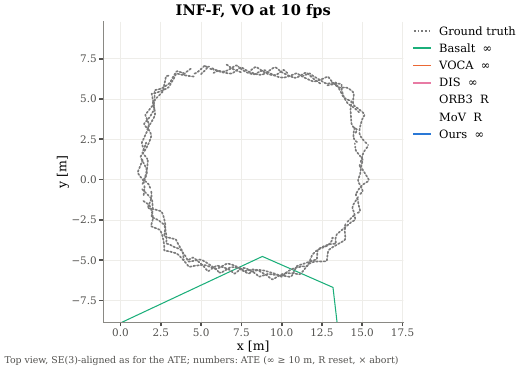} \\
  \end{tabular}
    \caption{\textbf{Trajectories} (top view, SE(3)-aligned to the ground truth as for the ATE) at 20\,fps (left) and 10\,fps (right), ordered by image motion from top to bottom. Grey: ground truth. Each panel gives the ATE of each method; $\infty$: diverged; R: reset; $\times$: abort.}
  \label{fig:supp_traj}
\end{figure*}

\paragraph{Qualitative results.}
\Cref{fig:supp_traj} shows the trajectories on eight sequences at 20\,fps (left) and 10\,fps (right), aligned to the ground truth as for the ATE and ordered by image motion as in \cref{fig:rank}b. At 20\,fps, TS-S is slow enough for all priors to track, and ours is about as accurate as VOCA and the DIS prior, so the prior does not degrade tracking where the image-based priors succeed, and Basalt drifts. On EGO-S and RWP-M ours drifts least, while Basalt diverges or aborts, and on TS-F every baseline diverges or resets while ours keeps tracking. At 10\,fps, ours stays within 1\,m on RW-S, while VOCA and the DIS prior reach an ATE of 7.0 and 8.4 m, and it is the only method that completes TLT-M and ROL-F. INF-F, one of the sequences beyond the sensor's search range discussed above, fails for every method.
 
\begin{table*}[p]
  \centering
  \caption{\textbf{Per-sequence results at 100\,fps}, sequences sorted by image motion as in \cref{fig:rank}b. Basalt: Basalt without a prior; DIS: DIS prior; ORB3: ORB-SLAM3; MoV: MoV-SLAM. $\infty$: diverged in that metric; $\circlearrowright$: reset; $\times$: abort. Bold: best per sequence and metric. MED: median over the sequences a method completes (--: fewer than five); SR: share of the 25 sequences it completes.}
  \label{tab:supp_seq100}
  \footnotesize
  \setlength{\tabcolsep}{4.5pt}
  \begin{tabular}{@{}l|cccccc|cccccc@{}}
    \toprule
    & \multicolumn{6}{c|}{ATE [m] (SE(3) aligned)} & \multicolumn{6}{c}{RTE [cm] (0.3\,s windows)} \\
    Seq. & Basalt & VOCA & DIS & ORB3 & MoV & Ours & Basalt & VOCA & DIS & ORB3 & MoV & Ours \\
    \midrule
ROL-S & 0.20 & $\times$ & 0.21 & \textbf{0.03} & $\circlearrowright$ & 0.13 & 0.96 & $\times$ & 0.97 & \textbf{0.92} & $\circlearrowright$ & 0.96 \\
PAN-S & 0.03 & \textbf{0.02} & 0.03 & 0.03 & $\circlearrowright$ & 0.03 & 0.54 & \textbf{0.50} & 0.58 & 0.84 & $\circlearrowright$ & 0.51 \\
TLT-S & $\times$ & $\times$ & 0.03 & \textbf{0.02} & $\circlearrowright$ & 0.04 & $\times$ & $\times$ & 0.73 & 0.88 & $\circlearrowright$ & \textbf{0.70} \\
TS-S & 0.55 & 0.27 & 0.64 & \textbf{0.05} & $\circlearrowright$ & 0.54 & 2.13 & 2.03 & 2.09 & \textbf{1.90} & $\circlearrowright$ & 2.19 \\
ROL-M & 0.14 & $\times$ & 0.27 & \textbf{0.03} & $\circlearrowright$ & 0.06 & 1.87 & $\times$ & 1.62 & \textbf{1.44} & $\circlearrowright$ & 1.75 \\
TF-S & 0.51 & 0.63 & 0.45 & 0.53 & $\circlearrowright$ & \textbf{0.41} & 1.26 & \textbf{1.19} & 1.25 & 2.56 & $\circlearrowright$ & 1.23 \\
RW-S & 0.50 & 0.60 & \textbf{0.37} & 0.46 & $\circlearrowright$ & 1.80 & \textbf{1.51} & 1.63 & 1.58 & 1.87 & $\circlearrowright$ & 1.52 \\
TLT-M & 0.10 & 0.18 & 0.11 & \textbf{0.05} & $\circlearrowright$ & $\times$ & \textbf{0.99} & 1.19 & 1.01 & 1.67 & $\circlearrowright$ & $\times$ \\
RWP-S & 0.49 & 0.73 & 0.44 & 0.49 & $\circlearrowright$ & \textbf{0.42} & \textbf{1.63} & 1.84 & 1.68 & 3.04 & $\circlearrowright$ & 1.72 \\
DYN & $\times$ & 2.78 & 2.79 & \textbf{1.39} & $\circlearrowright$ & $\times$ & $\times$ & 5.26 & 5.18 & \textbf{5.05} & $\circlearrowright$ & $\times$ \\
EGO-S & \textbf{0.29} & 0.77 & 0.32 & 0.42 & $\circlearrowright$ & 0.31 & 1.18 & 1.34 & \textbf{1.16} & 1.83 & $\circlearrowright$ & 1.22 \\
PAN-M & 0.06 & 0.06 & 0.05 & \textbf{0.03} & $\circlearrowright$ & 0.05 & \textbf{0.79} & 0.82 & 0.81 & 1.01 & $\circlearrowright$ & \textbf{0.79} \\
ROL-F & 0.04 & 0.14 & 0.05 & \textbf{0.02} & $\circlearrowright$ & 0.04 & 1.43 & 2.60 & 1.44 & \textbf{1.40} & $\circlearrowright$ & 1.42 \\
TS-F & 2.93 & 1.15 & 0.98 & \textbf{0.14} & $\circlearrowright$ & 0.94 & 2.72 & 2.50 & \textbf{2.22} & 3.85 & $\circlearrowright$ & 2.39 \\
EGO-F & $\infty$ & $\times$ & 8.70 & \textbf{0.32} & $\circlearrowright$ & $\times$ & 1.99 & $\times$ & \textbf{1.97} & 2.24 & $\circlearrowright$ & $\times$ \\
RW-M & 1.00 & 1.55 & \textbf{0.71} & $\circlearrowright$ & $\circlearrowright$ & 0.93 & 1.95 & 2.50 & 1.93 & $\circlearrowright$ & $\circlearrowright$ & \textbf{1.90} \\
RWP-M & 0.55 & 0.47 & 0.59 & \textbf{0.32} & $\circlearrowright$ & 0.58 & 1.44 & 1.52 & \textbf{1.41} & 3.25 & $\circlearrowright$ & \textbf{1.41} \\
TF-F & 0.71 & 1.66 & \textbf{0.53} & $\circlearrowright$ & $\circlearrowright$ & 0.78 & 2.63 & 2.64 & \textbf{2.44} & $\circlearrowright$ & $\circlearrowright$ & 2.59 \\
INF-S & 1.72 & 3.97 & 1.06 & 1.52 & $\circlearrowright$ & \textbf{1.04} & 1.83 & 4.39 & \textbf{1.81} & 3.69 & $\circlearrowright$ & 1.83 \\
RW-F & $\infty$ & $\times$ & \textbf{7.51} & $\circlearrowright$ & $\circlearrowright$ & $\infty$ & 4.64 & $\times$ & \textbf{4.18} & $\circlearrowright$ & $\circlearrowright$ & 4.96 \\
TLT-F & 0.56 & 0.38 & 0.61 & \textbf{0.04} & $\circlearrowright$ & 0.63 & 1.63 & 2.17 & \textbf{1.55} & 3.09 & $\circlearrowright$ & 1.56 \\
INF-F & $\infty$ & $\infty$ & \textbf{5.51} & $\circlearrowright$ & $\circlearrowright$ & $\infty$ & 8.53 & $\infty$ & \textbf{4.16} & $\circlearrowright$ & $\circlearrowright$ & 5.98 \\
RW-FT & $\infty$ & $\infty$ & $\infty$ & $\circlearrowright$ & $\circlearrowright$ & $\infty$ & 5.36 & 6.31 & 4.89 & $\circlearrowright$ & $\circlearrowright$ & \textbf{4.81} \\
RWP-F & $\infty$ & 0.90 & \textbf{0.36} & 0.68 & $\circlearrowright$ & 0.37 & 4.17 & 3.06 & \textbf{2.55} & 6.26 & $\circlearrowright$ & 2.58 \\
PAN-F & 1.72 & 0.62 & 0.61 & \textbf{0.03} & $\circlearrowright$ & 0.60 & 2.57 & 1.56 & \textbf{1.37} & 2.52 & $\circlearrowright$ & 1.38 \\
    \midrule
MED & 0.50 & 0.63 & 0.49 & \textbf{0.09} & -- & 0.42 & 1.57 & 1.94 & 1.60 & 2.07 & -- & \textbf{1.52} \\
SR [\%] & 72 & 72 & \textbf{96} & 80 & 0 & 76 & 72 & 72 & \textbf{96} & 80 & 0 & 76 \\
    \bottomrule
  \end{tabular}
\end{table*}
 
\begin{table*}[p]
  \centering
  \caption{\textbf{Per-sequence results at 50\,fps}, sequences sorted by image motion as in \cref{fig:rank}b. Basalt: Basalt without a prior; DIS: DIS prior; ORB3: ORB-SLAM3; MoV: MoV-SLAM. $\infty$: diverged in that metric; $\circlearrowright$: reset; $\times$: abort. Bold: best per sequence and metric. MED: median over the sequences a method completes (--: fewer than five); SR: share of the 25 sequences it completes.}
  \label{tab:supp_seq50}
  \footnotesize
  \setlength{\tabcolsep}{4.5pt}
  \begin{tabular}{@{}l|cccccc|cccccc@{}}
    \toprule
    & \multicolumn{6}{c|}{ATE [m] (SE(3) aligned)} & \multicolumn{6}{c}{RTE [cm] (0.3\,s windows)} \\
    Seq. & Basalt & VOCA & DIS & ORB3 & MoV & Ours & Basalt & VOCA & DIS & ORB3 & MoV & Ours \\
    \midrule
ROL-S & 0.19 & 0.19 & 0.29 & \textbf{0.03} & $\circlearrowright$ & 0.25 & 0.79 & 1.15 & \textbf{0.75} & 0.88 & $\circlearrowright$ & 0.81 \\
PAN-S & \textbf{0.02} & \textbf{0.02} & \textbf{0.02} & 0.03 & $\circlearrowright$ & \textbf{0.02} & 0.36 & 0.43 & 0.38 & 0.59 & $\circlearrowright$ & \textbf{0.34} \\
TLT-S & 0.04 & $\times$ & 0.04 & \textbf{0.03} & $\circlearrowright$ & 0.04 & 0.67 & $\times$ & 0.64 & 0.83 & $\circlearrowright$ & \textbf{0.62} \\
TS-S & 0.38 & 0.38 & 0.47 & \textbf{0.05} & $\circlearrowright$ & 0.48 & 1.60 & \textbf{1.54} & 1.78 & 1.93 & $\circlearrowright$ & 1.68 \\
ROL-M & 0.06 & 0.14 & 0.05 & \textbf{0.03} & $\circlearrowright$ & 0.06 & \textbf{1.28} & 1.91 & 1.30 & 1.51 & $\circlearrowright$ & 1.36 \\
TF-S & 0.33 & 0.40 & 0.36 & \textbf{0.25} & $\circlearrowright$ & 0.32 & 1.13 & 1.23 & 1.13 & 2.60 & $\circlearrowright$ & \textbf{1.11} \\
RW-S & 0.36 & 0.54 & 0.45 & \textbf{0.33} & $\circlearrowright$ & 0.41 & 1.26 & 1.42 & 1.22 & 1.64 & $\circlearrowright$ & \textbf{1.21} \\
TLT-M & 0.14 & 0.12 & 0.14 & \textbf{0.05} & $\circlearrowright$ & 0.14 & 0.82 & 1.06 & 0.82 & 1.86 & $\circlearrowright$ & \textbf{0.81} \\
RWP-S & \textbf{0.45} & 0.79 & \textbf{0.45} & 0.65 & $\circlearrowright$ & 0.49 & 1.53 & 1.81 & \textbf{1.48} & 3.44 & $\circlearrowright$ & 1.52 \\
DYN & 3.57 & 2.59 & 3.28 & \textbf{1.82} & $\circlearrowright$ & 2.57 & 4.62 & 4.34 & 4.43 & 4.22 & $\circlearrowright$ & \textbf{4.16} \\
EGO-S & 3.67 & 3.07 & 0.76 & \textbf{0.39} & $\circlearrowright$ & 0.74 & 1.81 & 1.37 & \textbf{1.09} & 1.89 & $\circlearrowright$ & \textbf{1.09} \\
PAN-M & 0.08 & 0.16 & 0.04 & \textbf{0.03} & $\circlearrowright$ & 0.04 & 0.70 & 0.77 & \textbf{0.66} & 1.09 & $\circlearrowright$ & 0.67 \\
ROL-F & 0.09 & 0.15 & 0.06 & \textbf{0.02} & $\circlearrowright$ & 0.06 & \textbf{1.40} & 2.93 & 1.41 & 1.41 & $\circlearrowright$ & 1.41 \\
TS-F & $\infty$ & 1.72 & \textbf{0.99} & $\circlearrowright$ & $\circlearrowright$ & \textbf{0.99} & 2.71 & 2.70 & 2.44 & $\circlearrowright$ & $\circlearrowright$ & \textbf{2.27} \\
EGO-F & $\infty$ & $\infty$ & $\infty$ & $\circlearrowright$ & $\circlearrowright$ & $\times$ & \textbf{1.90} & 2.41 & 2.08 & $\circlearrowright$ & $\circlearrowright$ & $\times$ \\
RW-M & 8.03 & 3.80 & 0.76 & $\circlearrowright$ & $\circlearrowright$ & \textbf{0.75} & 2.54 & 2.96 & \textbf{1.81} & $\circlearrowright$ & $\circlearrowright$ & \textbf{1.81} \\
RWP-M & 3.72 & 2.62 & \textbf{0.47} & 0.57 & $\circlearrowright$ & 0.70 & 2.13 & 2.18 & 1.38 & 5.05 & $\circlearrowright$ & \textbf{1.34} \\
TF-F & $\infty$ & 2.96 & 0.76 & $\circlearrowright$ & $\circlearrowright$ & \textbf{0.53} & 3.15 & 3.02 & 2.70 & $\circlearrowright$ & $\circlearrowright$ & \textbf{2.55} \\
INF-S & $\infty$ & 3.66 & \textbf{0.75} & 0.80 & $\circlearrowright$ & 1.04 & 4.47 & 5.43 & 1.95 & 4.11 & $\circlearrowright$ & \textbf{1.93} \\
RW-F & $\times$ & $\infty$ & $\infty$ & $\circlearrowright$ & $\circlearrowright$ & $\infty$ & $\times$ & $\infty$ & \textbf{4.31} & $\circlearrowright$ & $\circlearrowright$ & 4.49 \\
TLT-F & $\infty$ & 0.55 & 0.44 & \textbf{0.03} & $\circlearrowright$ & 0.36 & 3.58 & 3.40 & \textbf{1.49} & 1.97 & $\circlearrowright$ & 1.66 \\
INF-F & $\infty$ & $\infty$ & $\infty$ & $\circlearrowright$ & $\circlearrowright$ & $\infty$ & $\infty$ & $\infty$ & \textbf{6.08} & $\circlearrowright$ & $\circlearrowright$ & 6.47 \\
RW-FT & $\infty$ & $\times$ & $\infty$ & $\circlearrowright$ & $\circlearrowright$ & $\infty$ & $\infty$ & $\times$ & 4.76 & $\circlearrowright$ & $\circlearrowright$ & \textbf{4.74} \\
RWP-F & $\times$ & $\infty$ & $\infty$ & $\circlearrowright$ & $\circlearrowright$ & \textbf{7.13} & $\times$ & 6.98 & \textbf{3.06} & $\circlearrowright$ & $\circlearrowright$ & 3.59 \\
PAN-F & $\infty$ & 1.35 & 0.43 & \textbf{0.03} & $\circlearrowright$ & 0.44 & $\infty$ & 2.56 & 1.66 & 2.93 & $\circlearrowright$ & \textbf{1.53} \\
    \midrule
MED & 0.33 & 0.55 & 0.45 & \textbf{0.05} & -- & 0.44 & \textbf{1.28} & 1.91 & 1.39 & 1.89 & -- & 1.41 \\
SR [\%] & 60 & 76 & 80 & 68 & 0 & \textbf{84} & 60 & 76 & 80 & 68 & 0 & \textbf{84} \\
    \bottomrule
  \end{tabular}
\end{table*}
 
\begin{table*}[p]
  \centering
  \caption{\textbf{Per-sequence results at 20\,fps}, sequences sorted by image motion as in \cref{fig:rank}b. Basalt: Basalt without a prior; DIS: DIS prior; ORB3: ORB-SLAM3; MoV: MoV-SLAM. $\infty$: diverged in that metric; $\circlearrowright$: reset; $\times$: abort. Bold: best per sequence and metric. MED: median over the sequences a method completes (--: fewer than five); SR: share of the 25 sequences it completes. Summarized in \cref{tab:main} and \cref{fig:rank}.}
  \label{tab:supp_seq20}
  \footnotesize
  \setlength{\tabcolsep}{4.5pt}
  \begin{tabular}{@{}l|cccccc|cccccc@{}}
    \toprule
    & \multicolumn{6}{c|}{ATE [m] (SE(3) aligned)} & \multicolumn{6}{c}{RTE [cm] (0.3\,s windows)} \\
    Seq. & Basalt & VOCA & DIS & ORB3 & MoV & Ours & Basalt & VOCA & DIS & ORB3 & MoV & Ours \\
    \midrule
ROL-S & \textbf{0.03} & 0.04 & 0.04 & 0.07 & 0.47 & \textbf{0.03} & \textbf{0.52} & 0.69 & 0.55 & 0.99 & 6.64 & 0.53 \\
PAN-S & 0.07 & \textbf{0.03} & \textbf{0.03} & \textbf{0.03} & 0.14 & \textbf{0.03} & 0.35 & 0.32 & \textbf{0.30} & 0.65 & 1.37 & \textbf{0.30} \\
TLT-S & 0.05 & 0.05 & 0.04 & \textbf{0.03} & 0.06 & \textbf{0.03} & 0.58 & 0.74 & 0.55 & 0.91 & 1.32 & \textbf{0.54} \\
TS-S & 3.91 & \textbf{0.26} & 0.33 & $\circlearrowright$ & $\circlearrowright$ & 0.34 & \textbf{1.40} & 1.54 & 1.52 & $\circlearrowright$ & $\circlearrowright$ & 1.57 \\
ROL-M & 0.72 & 0.13 & \textbf{0.06} & $\circlearrowright$ & $\circlearrowright$ & 0.07 & 1.21 & 1.91 & \textbf{0.95} & $\circlearrowright$ & $\circlearrowright$ & 0.96 \\
TF-S & 6.30 & 0.81 & \textbf{0.29} & $\circlearrowright$ & $\circlearrowright$ & 0.33 & 1.30 & 1.35 & 1.11 & $\circlearrowright$ & $\circlearrowright$ & \textbf{1.08} \\
RW-S & $\infty$ & 0.57 & 0.48 & $\circlearrowright$ & $\circlearrowright$ & \textbf{0.37} & 1.48 & 1.31 & \textbf{1.11} & $\circlearrowright$ & $\circlearrowright$ & 1.13 \\
TLT-M & 7.18 & 1.03 & \textbf{0.11} & $\circlearrowright$ & $\circlearrowright$ & 0.12 & 1.66 & 1.04 & 0.81 & $\circlearrowright$ & $\circlearrowright$ & \textbf{0.80} \\
RWP-S & $\infty$ & 0.48 & $\infty$ & $\circlearrowright$ & $\circlearrowright$ & \textbf{0.24} & 2.64 & 1.65 & \textbf{1.44} & $\circlearrowright$ & $\circlearrowright$ & 1.46 \\
DYN & $\infty$ & 2.47 & \textbf{2.11} & $\circlearrowright$ & $\circlearrowright$ & 2.52 & $\infty$ & \textbf{4.15} & 4.51 & $\circlearrowright$ & $\circlearrowright$ & \textbf{4.15} \\
EGO-S & $\infty$ & 4.33 & 4.27 & $\circlearrowright$ & $\circlearrowright$ & \textbf{2.00} & 2.33 & 1.34 & 1.09 & $\circlearrowright$ & $\circlearrowright$ & \textbf{1.08} \\
PAN-M & $\infty$ & $\infty$ & 0.06 & \textbf{0.03} & $\circlearrowright$ & 0.06 & 3.86 & 0.97 & 0.69 & 1.13 & $\circlearrowright$ & \textbf{0.68} \\
ROL-F & $\infty$ & 1.29 & 0.92 & $\circlearrowright$ & $\circlearrowright$ & \textbf{0.09} & $\infty$ & $\infty$ & 1.61 & $\circlearrowright$ & $\circlearrowright$ & \textbf{1.51} \\
TS-F & $\infty$ & $\infty$ & $\infty$ & $\circlearrowright$ & $\circlearrowright$ & \textbf{1.62} & $\infty$ & 3.11 & 2.63 & $\circlearrowright$ & $\circlearrowright$ & \textbf{2.45} \\
EGO-F & $\infty$ & $\infty$ & $\infty$ & $\circlearrowright$ & $\circlearrowright$ & $\infty$ & $\infty$ & 3.42 & 1.92 & $\circlearrowright$ & $\circlearrowright$ & \textbf{1.81} \\
RW-M & $\infty$ & $\infty$ & $\infty$ & $\circlearrowright$ & $\circlearrowright$ & \textbf{2.38} & $\infty$ & 5.09 & 2.60 & $\circlearrowright$ & $\circlearrowright$ & \textbf{2.20} \\
RWP-M & $\times$ & 1.25 & 1.56 & $\circlearrowright$ & $\circlearrowright$ & \textbf{0.63} & $\times$ & 2.44 & 1.75 & $\circlearrowright$ & $\circlearrowright$ & \textbf{1.64} \\
TF-F & $\infty$ & $\infty$ & $\infty$ & $\circlearrowright$ & $\circlearrowright$ & \textbf{1.84} & $\infty$ & 3.18 & 3.20 & $\circlearrowright$ & $\circlearrowright$ & \textbf{2.61} \\
INF-S & $\infty$ & $\infty$ & $\infty$ & $\circlearrowright$ & $\circlearrowright$ & $\infty$ & $\infty$ & $\infty$ & 5.85 & $\circlearrowright$ & $\circlearrowright$ & \textbf{3.11} \\
RW-F & $\infty$ & $\infty$ & $\infty$ & $\circlearrowright$ & $\circlearrowright$ & $\infty$ & $\infty$ & $\infty$ & $\infty$ & $\circlearrowright$ & $\circlearrowright$ & $\infty$ \\
TLT-F & $\infty$ & $\infty$ & $\infty$ & $\circlearrowright$ & $\circlearrowright$ & \textbf{5.92} & $\infty$ & $\infty$ & 2.89 & $\circlearrowright$ & $\circlearrowright$ & \textbf{1.97} \\
INF-F & $\infty$ & $\infty$ & $\infty$ & $\circlearrowright$ & $\circlearrowright$ & $\infty$ & $\infty$ & $\infty$ & $\infty$ & $\circlearrowright$ & $\circlearrowright$ & $\infty$ \\
RW-FT & $\infty$ & $\infty$ & $\infty$ & $\circlearrowright$ & $\circlearrowright$ & $\infty$ & $\infty$ & $\infty$ & $\infty$ & $\circlearrowright$ & $\circlearrowright$ & $\infty$ \\
RWP-F & $\infty$ & $\infty$ & $\infty$ & $\circlearrowright$ & $\circlearrowright$ & $\infty$ & $\infty$ & $\infty$ & $\infty$ & $\circlearrowright$ & $\circlearrowright$ & $\infty$ \\
PAN-F & $\infty$ & $\infty$ & $\infty$ & $\circlearrowright$ & $\circlearrowright$ & \textbf{5.79} & $\infty$ & 7.61 & 8.93 & $\circlearrowright$ & $\circlearrowright$ & \textbf{3.13} \\
    \midrule
MED & 0.72 & 0.52 & \textbf{0.29} & -- & -- & 0.34 & 1.21 & 1.35 & \textbf{1.09} & -- & -- & 1.46 \\
SR [\%] & 28 & 48 & 52 & 16 & 12 & \textbf{76} & 28 & 48 & 52 & 16 & 12 & \textbf{76} \\
    \bottomrule
  \end{tabular}
\end{table*}
 
\begin{table*}[p]
  \centering
  \caption{\textbf{Per-sequence results at 10\,fps}, sequences sorted by image motion as in \cref{fig:rank}b. Basalt: Basalt without a prior; DIS: DIS prior; ORB3: ORB-SLAM3; MoV: MoV-SLAM. $\infty$: diverged in that metric; $\circlearrowright$: reset; $\times$: abort. Bold: best per sequence and metric. MED: median over the sequences a method completes (--: fewer than five); SR: share of the 25 sequences it completes. Summarized in \cref{tab:main} and \cref{fig:supp_rank10}.}
  \label{tab:supp_seq10}
  \footnotesize
  \setlength{\tabcolsep}{4.5pt}
  \begin{tabular}{@{}l|cccccc|cccccc@{}}
    \toprule
    & \multicolumn{6}{c|}{ATE [m] (SE(3) aligned)} & \multicolumn{6}{c}{RTE [cm] (0.3\,s windows)} \\
    Seq. & Basalt & VOCA & DIS & ORB3 & MoV & Ours & Basalt & VOCA & DIS & ORB3 & MoV & Ours \\
    \midrule
ROL-S & 0.03 & 0.05 & \textbf{0.02} & 0.21 & 0.49 & \textbf{0.02} & 0.43 & 0.68 & \textbf{0.39} & 1.80 & 6.77 & 0.41 \\
PAN-S & $\infty$ & 0.04 & 0.54 & \textbf{0.02} & $\circlearrowright$ & \textbf{0.02} & 0.32 & 0.36 & 0.30 & 0.54 & $\circlearrowright$ & \textbf{0.28} \\
TLT-S & $\infty$ & 0.06 & \textbf{0.05} & 0.29 & $\circlearrowright$ & \textbf{0.05} & 0.95 & 0.75 & 0.50 & 1.90 & $\circlearrowright$ & \textbf{0.49} \\
TS-S & $\infty$ & 0.31 & \textbf{0.27} & $\circlearrowright$ & $\circlearrowright$ & 0.31 & 2.83 & 2.00 & \textbf{1.53} & $\circlearrowright$ & $\circlearrowright$ & 1.65 \\
ROL-M & $\infty$ & 1.41 & 0.15 & $\circlearrowright$ & $\circlearrowright$ & \textbf{0.07} & 3.39 & 5.44 & 1.04 & $\circlearrowright$ & $\circlearrowright$ & \textbf{0.98} \\
TF-S & $\infty$ & \textbf{0.88} & 5.14 & $\circlearrowright$ & $\circlearrowright$ & 1.68 & 2.30 & 1.46 & \textbf{1.22} & $\circlearrowright$ & $\circlearrowright$ & 1.23 \\
RW-S & $\infty$ & 6.97 & 8.40 & $\circlearrowright$ & $\circlearrowright$ & \textbf{0.69} & $\infty$ & 1.83 & 1.29 & $\circlearrowright$ & $\circlearrowright$ & \textbf{1.26} \\
TLT-M & $\infty$ & $\infty$ & $\infty$ & $\circlearrowright$ & $\circlearrowright$ & \textbf{0.19} & $\infty$ & 2.29 & 1.14 & $\circlearrowright$ & $\circlearrowright$ & \textbf{0.95} \\
RWP-S & $\infty$ & 2.54 & 4.90 & $\circlearrowright$ & $\circlearrowright$ & \textbf{2.09} & $\infty$ & 2.47 & 1.76 & $\circlearrowright$ & $\circlearrowright$ & \textbf{1.57} \\
DYN & $\infty$ & \textbf{9.19} & $\infty$ & $\circlearrowright$ & $\circlearrowright$ & $\infty$ & $\infty$ & 5.20 & 4.86 & $\circlearrowright$ & $\circlearrowright$ & \textbf{3.58} \\
EGO-S & $\infty$ & $\infty$ & $\infty$ & $\circlearrowright$ & $\circlearrowright$ & $\infty$ & $\infty$ & 2.52 & 1.37 & $\circlearrowright$ & $\circlearrowright$ & \textbf{1.15} \\
PAN-M & $\infty$ & \textbf{0.15} & 1.21 & $\circlearrowright$ & $\circlearrowright$ & 0.37 & $\infty$ & 1.52 & 1.12 & $\circlearrowright$ & $\circlearrowright$ & \textbf{0.84} \\
ROL-F & $\infty$ & $\infty$ & $\infty$ & $\circlearrowright$ & $\circlearrowright$ & \textbf{0.88} & $\infty$ & $\infty$ & $\infty$ & $\circlearrowright$ & $\circlearrowright$ & \textbf{2.06} \\
TS-F & $\infty$ & $\infty$ & $\infty$ & $\circlearrowright$ & $\circlearrowright$ & $\infty$ & $\infty$ & 6.75 & 3.32 & $\circlearrowright$ & $\circlearrowright$ & \textbf{3.04} \\
EGO-F & $\infty$ & $\infty$ & $\infty$ & $\circlearrowright$ & $\circlearrowright$ & $\infty$ & $\infty$ & $\infty$ & 7.69 & $\circlearrowright$ & $\circlearrowright$ & \textbf{3.03} \\
RW-M & $\infty$ & $\infty$ & $\infty$ & $\circlearrowright$ & $\circlearrowright$ & $\infty$ & $\infty$ & $\infty$ & $\infty$ & $\circlearrowright$ & $\circlearrowright$ & \textbf{3.68} \\
RWP-M & $\infty$ & $\infty$ & $\infty$ & $\circlearrowright$ & $\circlearrowright$ & \textbf{8.93} & $\infty$ & 8.55 & 9.17 & $\circlearrowright$ & $\circlearrowright$ & \textbf{2.51} \\
TF-F & $\infty$ & $\infty$ & $\infty$ & $\circlearrowright$ & $\circlearrowright$ & $\infty$ & $\infty$ & $\infty$ & 5.43 & $\circlearrowright$ & $\circlearrowright$ & \textbf{3.83} \\
INF-S & $\infty$ & $\infty$ & $\infty$ & $\circlearrowright$ & $\circlearrowright$ & $\infty$ & $\infty$ & $\infty$ & $\infty$ & $\circlearrowright$ & $\circlearrowright$ & \textbf{7.67} \\
RW-F & $\infty$ & $\infty$ & $\infty$ & $\circlearrowright$ & $\times$ & $\infty$ & $\infty$ & $\infty$ & $\infty$ & $\circlearrowright$ & $\times$ & $\infty$ \\
TLT-F & $\infty$ & $\infty$ & $\infty$ & $\circlearrowright$ & $\circlearrowright$ & $\infty$ & $\infty$ & $\infty$ & $\infty$ & $\circlearrowright$ & $\circlearrowright$ & \textbf{2.78} \\
INF-F & $\infty$ & $\infty$ & $\infty$ & $\circlearrowright$ & $\circlearrowright$ & $\infty$ & $\infty$ & $\infty$ & $\infty$ & $\circlearrowright$ & $\circlearrowright$ & $\infty$ \\
RW-FT & $\infty$ & $\infty$ & $\infty$ & $\circlearrowright$ & $\circlearrowright$ & $\infty$ & $\infty$ & $\infty$ & $\infty$ & $\circlearrowright$ & $\circlearrowright$ & $\infty$ \\
RWP-F & $\infty$ & $\infty$ & $\infty$ & $\circlearrowright$ & $\circlearrowright$ & $\infty$ & $\infty$ & $\infty$ & $\infty$ & $\circlearrowright$ & $\circlearrowright$ & $\infty$ \\
PAN-F & $\infty$ & $\infty$ & $\infty$ & $\circlearrowright$ & $\circlearrowright$ & $\infty$ & $\infty$ & $\infty$ & $\infty$ & $\circlearrowright$ & $\circlearrowright$ & $\infty$ \\
    \midrule
MED & -- & 0.60 & 0.54 & -- & -- & \textbf{0.34} & -- & 1.68 & 1.12 & -- & -- & \textbf{1.10} \\
SR [\%] & 4 & 40 & 36 & 12 & 4 & \textbf{48} & 4 & 40 & 36 & 12 & 4 & \textbf{48} \\
    \bottomrule
  \end{tabular}
\end{table*}
 
\clearpage
\section{Wider KLT search instead of a prior}
\label{sec:supp_pyramid}
Basalt's KLT uses a pyramid of three levels (coarsest 80$\times$60\,px at VGA) and at most five iterations per level. We extend it to four levels (40$\times$30\,px) and five levels (20$\times$15\,px) with up to 10 or 20 iterations per level, without a prior and with everything else unchanged (\cref{tab:supp_pyramid}). Four levels complete 12 sequences at 20\,fps and 5 at 10\,fps, against 7 and 1 for the default. A fifth level completes no additional sequence and raises the RTE on the sequences both complete by a factor of 3.1 at 20\,fps and 2.6 at 10\,fps; more iterations do not change this. Our prior with the default pyramid completes 19 and 12.
 
\begin{table}[htbp]
  \centering
  \caption{\textbf{Basalt with a wider KLT search}, no prior: sequences completed (of 25) and median RTE [cm] / ATE [m] over them.}
  \label{tab:supp_pyramid}
  \footnotesize
  \setlength{\tabcolsep}{4pt}
  \begin{tabular}{@{}lcc|cc@{}}
    \toprule
    & \multicolumn{2}{c|}{20\,fps} & \multicolumn{2}{c}{10\,fps} \\
    Levels / iterations & done & RTE / ATE & done & RTE / ATE \\
    \midrule
    3 / 5 (default) & 7 & 1.21 / 0.72 & 1 & -- / -- \\
    4 / 10 & 12 & 1.21 / 0.47 & 5 & 0.71 / 0.11 \\
    5 / 10 & 10 & 3.41 / 1.25 & 5 & 2.69 / 0.53 \\
    5 / 20 & 10 & 3.33 / 0.98 & 4 & -- / -- \\
    \midrule
    Ours, 3 / 5 & 19 & 1.46 / 0.34 & 12 & 1.10 / 0.34 \\
    \bottomrule
  \end{tabular}
\end{table}

\section{Sensor}
\label{sec:supp_sensor}
This section adds to \cref{sec:sensor} the properties of the encoded stream that the prior relies on, and the data rate and power of the sensor in the mode we use.
 
\paragraph{Motion vectors.}
For each block, the chip searches the previous frame as reconstructed by its own encoder, so that a decoder reproduces exactly the frame the chip predicts from. Each vector is coded in one byte. A block that moves more than 7\,px in one step saturates at the border of the search window; at 500\,fps, this range corresponds to 3500\,px/s.
 
\paragraph{Data rates.}
Per camera, raw 8-bit VGA at 500\,fps amounts to 153.6\,MB/s. The encoded stream of our recordings, with an I-frame every 10\,ms and all P-frames including their residuals, measures 36.8\,MB/s (median over the recordings), about 4$\times$ less. The motion vectors account for at most 1.9\,MB/s of it (4.8\,kB per P-frame) and the I-frame coefficients for 9.6\,MB/s. The prior uses only these two parts, and the VO decodes only the I-frames it tracks; the P-frame residuals are never used.
 
\paragraph{Power.}
The camera board monitors the sensor's supply rails (INA236, about 19 readings per second), and every recording logs them. At 500\,fps in the wavelet-motion mode, a sensor draws 61.2\,mW (median over the 25 recordings of one camera, range 60.4--61.5\,mW): 39.1\,mW on the digital core, 10.5\,mW on the analog rail and 11.6\,mW on the two MIPI interface rails. We did not measure the power of the host processing, whose cost we report as compute in \cref{tab:cost}.
 
\section{Method details}
\label{sec:supp_method}
\begin{figure*}[htbp]
  \centering
  \includegraphics[width=\linewidth]{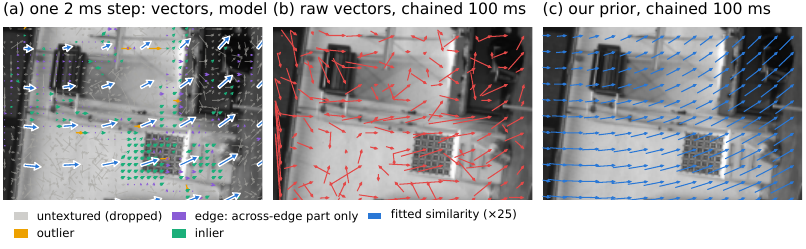}
  \caption{\textbf{From noisy block vectors to a prior} (ROL-M). (a)~One 2\,ms step: the chip's vectors (drawn 5$\times$ longer) on the decoded frame, by their role in the fit. Untextured blocks are dropped; edge blocks (purple) are drawn as their component across the edge, the only part the fit uses. Blue: the fitted similarity (\cref{eq:sim}), drawn 25$\times$ longer. (b)~Chaining each block's raw vectors over the 50 steps between two VO frames at 10\,fps accumulates their noise. (c)~Chaining the per-step models (\cref{eq:chain}) gives the rotation the camera made. Arrows in (b,c) point from a block's position in the later frame to its predicted position in the earlier one.}
  \label{fig:supp_method}
\end{figure*}
 
\Cref{fig:supp_method} illustrates \cref{sec:model,sec:chain}, and \cref{tab:supp_params} lists all parameters. None of the parameters was tuned per sequence or per VO rate.
 
\paragraph{Texture.}
The texture of block $i$ is $\tau_i=\alpha\sum_{(u,v)\neq(0,0)}|c_i(u,v)|$, the sum of the magnitudes of its detail coefficients in the latest I-frame; large values mean strong intensity variation within the block. We choose $\alpha=5/46$ so that $\tau_i$ is on the scale of the mean image-gradient magnitude in grey levels per pixel. The score thus measures texture without decoding the frame, and closely matches the gradient computed on the decoded image: on RW-M the two correlate at 0.98, and $\tau_i\geq5$ keeps 97\,\% of the blocks that a gradient threshold of 5 keeps.
 
\paragraph{Fit.}
Coordinates are centred on the image centre before solving \cref{eq:ls}. A block is usable if it is textured and has a vector, and a sensor step (one P-frame, 2\,ms) needs at least 50 usable blocks for a model to be fitted. The previous-step hypothesis reuses the model of the preceding P-frame only within the same I-frame group (one I-frame and its four P-frames); the first P-frame after an I-frame starts from the histogram hypothesis. The histogram hypothesis is the mode of the two-dimensional histogram of the integer vectors of the full (non-edge) blocks, used as a pure translation. RANSAC samples pairs of full blocks and scores each hypothesis on about 300 blocks, taking every $n$-th usable block so that they cover the whole image; the number of samples is adapted to the best inlier share for 99.9\,\% confidence and capped at 30.
 
\paragraph{Chaining and lookup.}
The models of the two cameras are fitted independently, and each camera's features take the prior of their own camera. I-frame steps and steps whose model was rejected take the most recent earlier model (\cref{sec:chain}). The chained map $M_j$ is evaluated once per VO frame at the 4800 block centres and stored as one integer displacement per block, which the VO reads in the same way as VOCA's motion-vector grid.
 
\begin{table}[htbp]
  \centering
  \caption{\textbf{Parameters} of the prior, identical for all sequences, rates and cameras.}
  \label{tab:supp_params}
  \footnotesize
  \setlength{\tabcolsep}{3pt}
  \begin{tabular}{@{}lr@{}}
    \toprule
    Parameter & Value \\
    \midrule
    texture threshold $\tau_{\min}$ (grey levels / px) & 5 \\
    texture scale $\alpha$ & 5/46 \\
    edge coherence threshold & 0.9 \\
    inlier threshold & 2\,px \\
    acceptance share of a hypothesis & 30\,\% \\
    min.\ usable blocks / inliers per step & 50 / 20 \\
    RANSAC confidence / max.\ samples & 99.9\,\% / 30 \\
    RANSAC scoring subset & $\approx$300 blocks \\
    refit iterations & 2 \\
    KLT agreement threshold (\cref{sec:klt}) & 0.05\,px \\
    Gaussian blur $\sigma$ & 1\,px \\
    \bottomrule
  \end{tabular}
\end{table}
 
\section{Dataset details}
\label{sec:supp_dataset}
\paragraph{Recording.}
Both sensors are mounted on one rig and record at 500\,fps in the wavelet-motion mode, each to its own host connection. We store the complete encoded streams, from which every frame, motion vector and wavelet coefficient can be recovered. The sensor timestamps of both cameras are mapped to one host clock, on which the frames of the two cameras are paired and the ground truth is given. The VO frames of a given rate are the I-frames at that rate (every I-frame at 100\,fps, every second one at 50\,fps, and so on), decoded from the stream; the motion vectors between them come from the same stream.
 
\paragraph{Ground truth.}
The motion-capture system tracks the marker body of the rig at 120\,Hz. We transfer its pose to the left camera with the transformation between the two, obtained from the rig's CAD model and the camera calibration. The motion-capture clock is aligned to the sensor clock per sequence: coarsely from short shakes of the rig at the start and end of each recording, then finely ($\pm$40\,ms in steps of 0.1\,ms) by matching the rotation between consecutive motion-capture poses to the rotation measured by a gyroscope on the rig. Poses where the motion-capture system lost the rig or swapped markers are removed, and the evaluation splits the ground truth at gaps longer than 50\,ms (\cref{sec:supp_protocol}). The evaluated part of each sequence starts 2\,s after the start shakes and ends 1\,s before the end shakes.
 
\paragraph{Camera motion.}
The image motion in \cref{tab:sequences,fig:dataset} depends on the lens: with a field of view of 29.6$^\circ$, a given rotation moves the image by more pixels than with a wide-angle lens. \Cref{tab:supp_motion} therefore also reports the motion of the camera itself, measured by the motion-capture system. At the 90th percentile, the angular speed reaches 276\,$^\circ$/s (ROL-F) and the linear speed 3.6\,m/s (TF-F).
 
\begin{table}[htbp]
  \centering
  \caption{\textbf{Camera motion} from the motion-capture system over the evaluated part of each sequence (50\,ms differences): angular speed $\omega$ [$^\circ$/s] and linear speed $v$ [m/s], median and 90th percentile.}
  \label{tab:supp_motion}
  \scriptsize
  \setlength{\tabcolsep}{2.4pt}
  \begin{tabular*}{0.7\linewidth}{@{\extracolsep{\fill}}lrrrr|lrrrr@{}}
    \toprule
    & \multicolumn{2}{c}{$\omega$} & \multicolumn{2}{c|}{$v$} & & \multicolumn{2}{c}{$\omega$} & \multicolumn{2}{c}{$v$} \\
    Seq. & med. & P90 & med. & P90 & Seq. & med. & P90 & med. & P90 \\
    \midrule
    ROL-S & 31 & 49 & 0.07 & 0.11 & RW-S & 26 & 46 & 0.67 & 0.78 \\
    ROL-M & 95 & 137 & 0.21 & 0.31 & RW-M & 62 & 104 & 0.75 & 0.96 \\
    ROL-F & 212 & 276 & 0.40 & 0.60 & RW-F & 140 & 233 & 0.94 & 1.30 \\
    PAN-S & 11 & 15 & 0.08 & 0.12 & RW-FT & 135 & 226 & 0.98 & 1.38 \\
    PAN-M & 40 & 53 & 0.34 & 0.44 & RWP-S & 31 & 52 & 0.70 & 0.82 \\
    PAN-F & 82 & 139 & 0.70 & 1.23 & RWP-M & 61 & 89 & 0.84 & 1.10 \\
    TLT-S & 16 & 27 & 0.03 & 0.08 & RWP-F & 135 & 227 & 1.02 & 1.39 \\
    TLT-M & 31 & 48 & 0.04 & 0.08 & INF-S & 106 & 149 & 0.97 & 1.28 \\
    TLT-F & 74 & 123 & 0.10 & 0.17 & INF-F & 185 & 249 & 1.36 & 1.81 \\
    TS-S & 17 & 30 & 1.10 & 1.34 & EGO-S & 32 & 61 & 0.60 & 0.76 \\
    TS-F & 37 & 70 & 1.84 & 2.95 & EGO-F & 46 & 95 & 0.67 & 1.97 \\
    TF-S & 18 & 39 & 0.52 & 1.60 & DYN & 20 & 56 & 0.21 & 0.89 \\
    TF-F & 46 & 118 & 1.65 & 3.60 & & & & & \\
    \bottomrule
  \end{tabular*}
\end{table}
 
\section{Evaluation protocol}
\label{sec:supp_protocol}

\paragraph{Association.}
The ground truth contains gaps where the motion-capture system lost the rig or swapped markers and the affected poses were removed (\cref{sec:supp_dataset}). Each estimated pose is paired with the ground-truth pose closest in time, if one lies within 10\,ms; estimated poses without one, \eg inside a gap, are not evaluated. Gaps longer than 50\,ms split the ground truth into segments.

\paragraph{ATE.}
The estimated positions are aligned to the associated ground-truth positions by the least-squares rigid transformation (SE(3), no scale~\cite{umeyama1991}). The ATE is the root mean square of the remaining position errors over the whole trajectory, in m.
 
\paragraph{RTE.}
For every estimated pose at time $t$, we take the estimated pose at $t+0.3$\,s (within $\pm$20\,ms) and compare the relative motion between the two with that of the ground truth over the same two poses, expressed in the frame of the earlier pose. Pairs whose two ground-truth poses lie in different segments are skipped. The RTE of a sequence is the median of the translational errors of all pairs, in cm. With the window defined in time, it spans three frames at 10\,fps and thirty at 100\,fps.
 
\paragraph{Success.}
A run counts as diverged if its ATE reaches 10\,m or its RTE 10\,cm, the thresholds of VOCA~\cite{voca2026}, and aborts if it ends without a trajectory. A SLAM system that starts a new map after losing track is evaluated on its largest map, and counts as a reset if that map covers at most half of the frames. A sequence counts as completed if both its ATE and RTE are below the thresholds. Medians over sequences are reported only if at least five sequences are completed.

\paragraph{Repeated runs.}
Our method, ORB-SLAM3 and MoV-SLAM are stochastic. Our prior is stochastic only through the RANSAC fallback, which is used in about 2\,\% of the sensor steps (\cref{sec:model}), but a different model in one step propagates through the VO. We run these three methods three times at 20 and 10\,fps and once at 100 and 50\,fps. The per-sequence value is the median over the runs that neither reset nor abort, and the sequence fails if most runs do. Counted per single run instead, our method completes 20, 19 and 19 of the 25 sequences at 20\,fps and 12, 12 and 14 at 10\,fps (19 and 12 for the median). Basalt, VOCA and the DIS prior are deterministic and run once.
 
\section{Baseline configurations}
\label{sec:supp_baselines}

\paragraph{Basalt-based methods.}
Basalt, VOCA, the DIS prior and ours all use Basalt's stereo VO (visual only, square-root bundle adjustment) with the VO configuration shipped with VOCA. Only one parameter is changed, namely an initial depth of 6\,m instead of 2\,m for stereo matching, since the walls of our arena are about 6\,m from the camera on average. All use the VOCA frontend with the initialization rule of \cref{sec:klt} and the Gaussian blur ($\sigma=1$\,px) on the decoded frames. Only the prior differs.
 
\paragraph{VOCA.}
The decoded frames of the given rate are encoded with libx264 as in VOCA~\cite{voca2026}: two passes at 500\,kbit/s, UMH motion search over $\pm$64\,px, 8$\times$8 and 4$\times$4 partitions, sub-pixel refinement level 6, one reference frame, no B-frames, and an I-frame interval of at most 1000 frames with x264's scene-cut detection left on (1.4\,\% of the frames at 20\,fps are I-frames). The encoder's motion vectors seed KLT, and the VO tracks the decoded H.264 frames.
 
\paragraph{DIS prior.}
OpenCV's DIS optical flow~\cite{kroeger2016dis} (medium preset) from each VO frame to the previous one. Per 8$\times$8 block, the median flow, rounded to integer pixels, is the prior, in the same format as ours.
 
\paragraph{ORB-SLAM3.}
Stereo mode on the decoded Aeveon frames with the calibration of the dataset, 1200 ORB features per image, 8 pyramid levels (scale factor 1.2), FAST thresholds 20 / 7, a close/far depth threshold of 60 baselines, and loop closing disabled, so that it runs as odometry with local mapping.
 
\paragraph{MoV-SLAM.}
Stereo mode on rectified frames, interleaved left/right into one H.264 stream with the settings of its authors (x264 preset \emph{fast}, the partition and search settings above, with two reference frames) and VOCA's bit budget of 500\,kbit/s per camera. Its poses are transformed back from the rectified to the sensor frame for evaluation.
 
\paragraph{Compute.}
All times in \cref{tab:cost} are measured single-threaded, pinned to one performance core of an Intel Core i7-1365U, on the same sequences for every method. The prior's time covers reading the vectors and coefficients, the texture and edge computation, the fit and the chaining. Decoding covers only the I-frames the VO tracks. The VO time is the median over three sequences of Basalt's frontend and backend with the given prior. VOCA's encoding runs x264 in software; a hardware encoder would reduce this part.

\end{document}